\PassOptionsToPackage{table}{xcolor}
\documentclass[acmsmall,screen,nonacm]{acmart}
\setcitestyle{numbers,sort&compress}

\usepackage{multirow}
\usepackage{makecell}
\usepackage{array}
\usepackage[ruled,vlined,linesnumbered]{algorithm2e}
\definecolor{rowhighlight}{RGB}{235,244,255}
\definecolor{subheadbg}{RGB}{243,245,248}

\newcommand{\method}{\textsc{MoEAD}}
\newcommand{\anchorgrad}{\textsc{AnchorGrad}}
\newcommand{\ie}{\textit{i.e.}}

\newcommand{\best}[1]{\textbf{#1}}
\newcommand{\second}[1]{\underline{#1}}

\makeatletter
\let\hyxmp@parse@acmart\relax
\makeatother
\begin{document}
\raggedbottom

\title[MoEAD: Efficient Heterogeneous MoE for Real-Time Driving]{MoEAD: Efficient Heterogeneous Behavior Mixture-of-Experts for Real-Time End-to-End Diffusion~Driving}

\author{Runxi Zhang}
\orcid{0009-0007-5907-0758}
\affiliation{%
  \department{Shanghai Research Institute for Intelligent Autonomous Systems}
  \institution{Tongji University}
  \city{Shanghai}
  \country{China}
}
\email{zhangrunxi@tongji.edu.cn}

\author{Hengke Chen}
\orcid{0009-0002-8396-646X}
\affiliation{%
  \institution{Coowa Robotics Co., Ltd.}
  \city{Shanghai}
  \country{China}
}
\email{chenhengke@cowarobot.com}

\author{Wenlong Liao}
\orcid{0009-0007-0708-8139}
\affiliation{%
  \institution{Coowa Robotics Co., Ltd.}
  \city{Shanghai}
  \country{China}
}
\email{volans.liao@cowarobot.com}

\author{Hui Xue}
\orcid{0009-0002-7452-0052}
\authornote{Project lead.}
\affiliation{%
  \institution{Coowa Robotics Co., Ltd.}
  \city{Shanghai}
  \country{China}
}
\email{liuqiang1@cowarobot.com}

\author{Wenhao Li}
\orcid{0000-0003-2985-1098}
\affiliation{%
  \department{School of Computer Science and Technology}
  \institution{Tongji University}
  \city{Shanghai}
  \country{China}
}
\email{whli@tongji.edu.cn}

\author{Bo Jin}
\orcid{0000-0003-1028-5989}
\authornote{Corresponding author.}
\affiliation{%
  \department{School of Computer Science and Technology}
  \department{Shanghai Research Institute for Intelligent Autonomous Systems}
  \institution{Tongji University}
  \city{Shanghai}
  \country{China}
}
\email{bjin@tongji.edu.cn}

\newcommand{\contactdetails}{%
\begin{tabular*}{\linewidth}{@{}l@{\extracolsep{\fill}}ll@{}}
\textbf{Author} & \textbf{Email} & \textbf{ORCID} \\
Runxi Zhang\textsuperscript{1} & \href{mailto:zhangrunxi@tongji.edu.cn}{\nolinkurl{zhangrunxi@tongji.edu.cn}} & \href{https://orcid.org/0009-0007-5907-0758}{0009-0007-5907-0758} \\
Hengke Chen\textsuperscript{2} & \href{mailto:chenhengke@cowarobot.com}{\nolinkurl{chenhengke@cowarobot.com}} & \href{https://orcid.org/0009-0002-8396-646X}{0009-0002-8396-646X} \\
Wenlong Liao\textsuperscript{2} & \href{mailto:volans.liao@cowarobot.com}{\nolinkurl{volans.liao@cowarobot.com}} & \href{https://orcid.org/0009-0007-0708-8139}{0009-0007-0708-8139} \\
Hui Xue\textsuperscript{2} & \href{mailto:liuqiang1@cowarobot.com}{\nolinkurl{liuqiang1@cowarobot.com}} & \href{https://orcid.org/0009-0002-7452-0052}{0009-0002-7452-0052} \\
Wenhao Li\textsuperscript{3} & \href{mailto:whli@tongji.edu.cn}{\nolinkurl{whli@tongji.edu.cn}} & \href{https://orcid.org/0000-0003-2985-1098}{0000-0003-2985-1098} \\
Bo Jin\textsuperscript{1,3} & \href{mailto:bjin@tongji.edu.cn}{\nolinkurl{bjin@tongji.edu.cn}} & \href{https://orcid.org/0000-0003-1028-5989}{0000-0003-1028-5989} \\
\end{tabular*}\newline
\textsuperscript{1}Shanghai Research Institute for Intelligent Autonomous Systems, Tongji University, Shanghai, China.\newline
\textsuperscript{2}Coowa Robotics Co., Ltd., Shanghai, China.\newline
\textsuperscript{3}School of Computer Science and Technology, Tongji University, Shanghai, China.}

\authorsaddresses{\contactdetails}
\renewcommand{\shortauthors}{Zhang et al.}
\begin{abstract}
The computational and memory demands of billion-parameter vision-language-action (VLA) foundation models create a growing efficiency gap for real-time autonomous driving.
We investigate how architectural specialization and shared computation can improve planning performance without scaling model size.
We propose \method{}, an efficient heterogeneous mixture-of-experts framework for end-to-end diffusion driving.
With only 12.56M trainable parameters atop a frozen ResNet-34 backbone, \method{} combines a shared diffusion base with four behavior-specific experts through per-trajectory Top-2 routing, generating diverse trajectory candidates in a single two-step denoising pass.
To address gradient imbalance and directional conflicts during multi-branch training, we introduce \anchorgrad{}, an asymmetric gradient coordinator that imposes relative norm bounds and a primary-centered trust region.
We establish a theoretical lower bound on primary-gradient alignment before optimizer preconditioning, with no additional inference cost.
On 12,146 NAVSIM \texttt{navtest} scenes, \method{} achieves a mean Predictive Driver Model Score of 89.98 across three inference-noise seeds, reaching a peak of 90.04 without online reinforcement learning.
On an NVIDIA RTX PRO 6000 at batch size one, \method{} achieves 39.2~FPS in eager FP32 with 322~MB of peak GPU memory and 110.4~FPS with FP32 CUDA Graph replay.
Expanding the candidate pool from 20 to 100 adds only 1.0~ms for \method{} versus 23.0~ms for repeated DiffusionDrive sampling with the same ranker in eager FP32.
Compared with WAM-Diff at its default reduced precision on the same GPU, \method{} in eager FP32 achieves a 167-fold inference speedup and uses 82 times less peak GPU memory.
These results demonstrate the potential of architectural specialization and computation sharing for efficient autonomous driving.
Code and model weights will be available at \url{https://github.com/COOWAI/MoEAD}.
\end{abstract}


\maketitle
\hypersetup{pdfcreator={LaTeX with hyperref}}

\section{Introduction}
\label{sec:intro}

A vehicle approaching a busy intersection may need to slow down for a pedestrian, follow a turning lane, or proceed through a gap in traffic. An end-to-end planner must consider these alternatives within a single planning cycle. Recent work uses billion-parameter vision-language and vision-language-action (VLA) foundation models to reason about such scenes~\cite{tian2025drivevlm,yang2026drivemoe,xu2025wamdiff}. In our single-GPU measurements, the two VLA mixture-of-experts (MoE) planners run at 0.23--3.8 frames per second (FPS) and require several gigabytes of memory (Table~\ref{tab:runtime}). How can a compact planner cover more maneuvers within a limited inference budget?

\begin{figure}[t]
  \centering
  \includegraphics[width=0.98\textwidth]{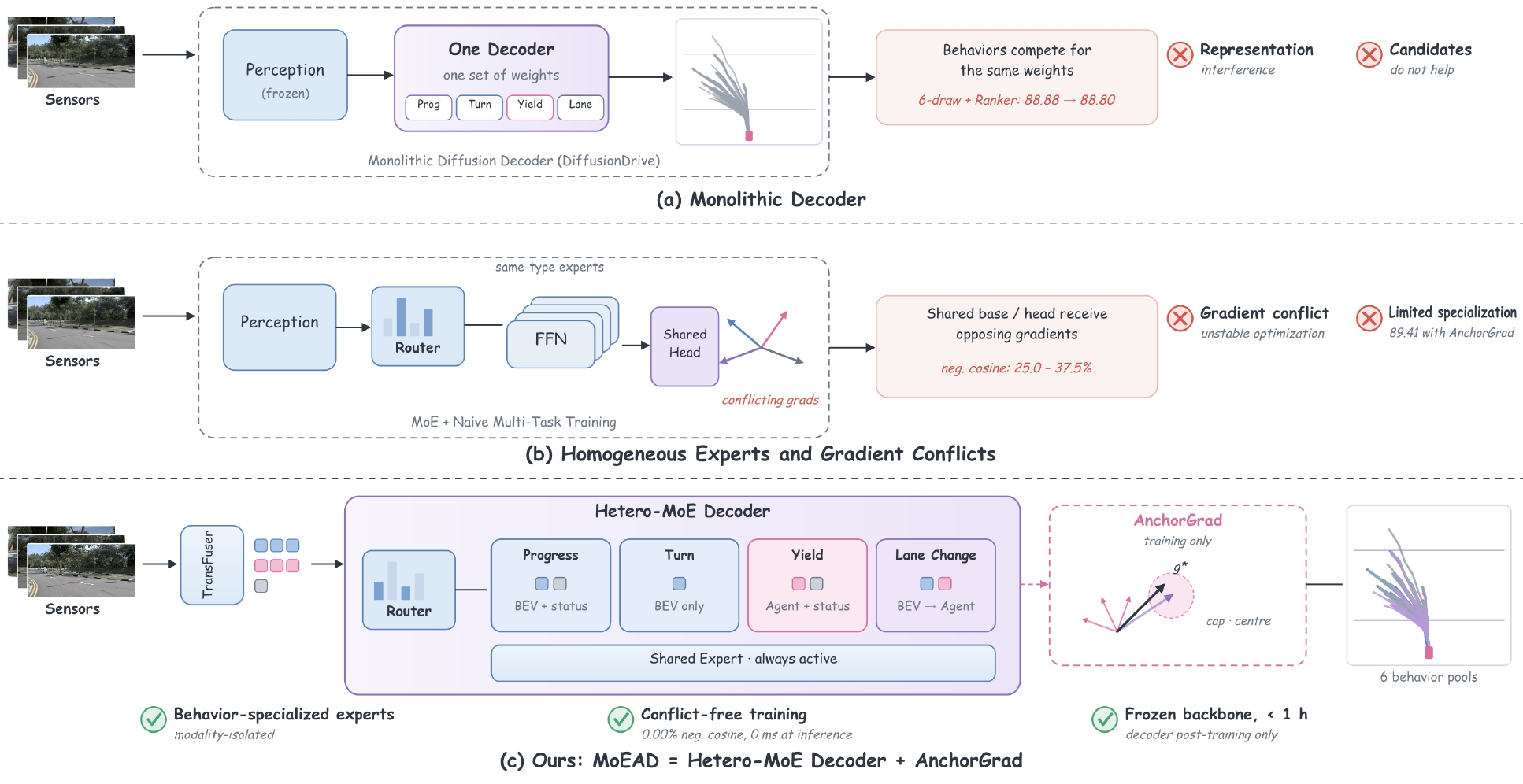}
  \caption{\textbf{Comparison of end-to-end diffusion planning paradigms.} (a) In our DiffusionDrive~\cite{liao2025diffusiondrive} reproduction with a frozen ranker, one and six draws score 88.88 and 88.80 PDMS, respectively. (b) The homogeneous feed-forward network (FFN) baseline scores 89.41 PDMS with \anchorgrad{} (Table~\ref{tab:hom_vs_het}). The gradient arrows illustrate a separate training configuration with uncoordinated supervision. (c) \textbf{\method{}} pairs a heterogeneous behavior MoE decoder with training-only \emph{\anchorgrad{}} coordination, reaching a peak of 90.04 PDMS on NAVSIM \texttt{navtest}.}
  \Description{Three-panel diagram comparing (a) monolithic diffusion decoders with cross-behavior representation interference, (b) homogeneous FFN MoE decoders operating on identical mixed features with multi-task gradient conflicts, and (c) MoEAD combining four heterogeneous behavior experts with training-only AnchorGrad coordination.}
  \label{fig:motivation}
\end{figure}

End-to-end planners predict trajectories from camera images, LiDAR point clouds, and ego motion~\cite{hu2023uniad,chitta2023transfuser,jiang2023vad}. A single regressed trajectory can average over incompatible maneuvers, while scoring a denser vocabulary of fixed trajectories increases computation~\cite{chen2026vadv2,li2024hydramdp,li2025wote}. By contrast, truncated diffusion planners such as DiffusionDrive~\cite{liao2025diffusiondrive} perform two-step denoising diffusion implicit model (DDIM) sampling around clustered trajectory priors to generate continuous alternatives. Each additional draw repeats the denoising process. In our NAVSIM experiment with the same frozen ranker, increasing the number of draws from one to six changes the Predictive Driver Model Score (PDMS) from 88.88 to 88.80 (Fig.~\ref{fig:motivation}a).

Turning and changing lanes both require road geometry. A lane change also requires estimating gaps between vehicles, while yielding depends on how nearby agents move. A shared diffusion decoder~\cite{liao2025diffusiondrive,zheng2026resad} must accommodate these different cues. Existing MoE planners fuse expert outputs into a single query before decoding~\cite{jiang2026expertad}, route mixed features through feed-forward experts~\cite{yang2026drivemoe,xu2025wamdiff}, or separate denoising by coordinate axis~\cite{feng2026d3moe}. We share perception and early trajectory refinement across maneuvers, then let each expert query additional scene features.

Sharing decoder parameters makes training harder. Progress and yielding can favor opposing actions, and their gradients can conflict (Fig.~\ref{fig:motivation}b). Differences in gradient magnitude also matter. At initialization, the naive weighted sum on the shared regression head has a cosine similarity of 0.99 with the human ground-truth (GT) imitation gradient and only 0.20 with the primary gradient (Table~\ref{tab:mtl}). Multi-task methods such as Nash-MTL~\cite{navon2022nashmtl} and Aligned-MTL~\cite{senushkin2023alignedmtl} balance multiple objectives. Our fused branch guides the next decoder layer and can serve as the sole output. The auxiliary branches supply alternatives. We therefore constrain how far the coordinated gradient can deviate from the primary direction.

To address these two design challenges, we propose \textbf{\method{}} (Fig.~\ref{fig:motivation}c), an end-to-end diffusion planning framework that couples heterogeneous expert design with asymmetric multi-task optimization. Our \textbf{Hetero-MoE Decoder} shares perception features and the first denoising step across candidates. Four experts specialize in progress, turning, yielding, and lane changes. A per-trajectory Top-2 router combines their residuals to refine the primary plan. At the final decoder layer of the second step, the shared head decodes the fused, shared, and four individual expert representations in parallel. During training, \textbf{\anchorgrad{}} coordinates gradients on the shared base and output head separately, using the gradient of a weighted sum of the fused and shared losses as the reference.

We evaluate \method{} on NAVSIM v1.1 using non-reactive simulation~\cite{dauner2024navsim}. With a frozen single-frame ResNet-34 backbone and no online reinforcement learning, \method{} averages \textbf{89.98 PDMS} across three inference-noise seeds on all 12,146 \texttt{navtest} scenes, with a peak of \textbf{90.04} (Table~\ref{tab:seeds}).

In a paired comparison with the same training targets, \anchorgrad{}, and a frozen ranker scoring 120 candidates, the heterogeneous decoder scores 89.75 PDMS compared with 89.41 for the homogeneous MoE (Table~\ref{tab:hom_vs_het}). The Progress branch achieves the highest ego progress, while the Lane Change branch leads in drivable area compliance among the five individually evaluated branches (Table~\ref{tab:causal}). Figure~\ref{fig:qualitative} shows example trajectories in four urban scenarios.

Our main contributions are summarized as follows:
\begin{itemize}
  \item We propose a \textbf{parameter-efficient heterogeneous MoE decoder} with 12.56M trainable parameters on a frozen perception backbone. Four behavior experts share a diffusion base and use maneuver-specific spatial sampling or cross-attention to query bird's-eye-view (BEV) or agent features. This design generates a primary plan and diverse alternatives in one two-step denoising pass.
  \item We introduce \textbf{\anchorgrad{}}, a training-only asymmetric gradient coordinator combining stop-gradient classification decoupling, relative norm capping, and primary-centered trust-region coordination. We prove a lower bound on the alignment of the coordinated gradient with the primary reference gradient before optimizer preconditioning (Proposition~\ref{prop:fidelity}). \anchorgrad{} adds no inference cost.
  \item We quantify the \textbf{cost of expanding the candidate pool} on an RTX PRO 6000 at batch size one (Table~\ref{tab:runtime}). In eager FP32, expanding the pool from 20 to 100 candidates adds \textbf{1.0\,ms} per frame for \method{} and \textbf{23.0\,ms} for repeated DiffusionDrive sampling. Both use the same ranker, and \method{} also applies a safety check. At 100 candidates, \method{} runs at \textbf{39.2 FPS} with \textbf{322\,MB} of peak GPU memory and reaches \textbf{110.4 FPS} with FP32 CUDA Graph replay. Relative to the measured WAM-Diff configuration at its default reduced precision, \method{} in eager FP32 achieves a $167\times$ speedup and uses approximately $1/82$ of the peak GPU memory.
\end{itemize}

\section{Related Work}
\label{sec:related}

\subsection{Generative and Multimodal End-to-End Autonomous Driving}
\label{sec:rel_e2e}

Early end-to-end driving planners (UniAD~\cite{hu2023uniad}, TransFuser~\cite{chitta2023transfuser}, PARA-Drive~\cite{weng2024paradrive}, and VAD~\cite{jiang2023vad}) directly regress a single ego trajectory from bird's-eye-view (BEV) or vectorized scene representations. Although simple and efficient, deterministic single-trajectory regression is prone to mode averaging at intersections with multiple plausible paths. To model multimodal uncertainty, VADv2~\cite{chen2026vadv2} discretizes continuous action spaces into fixed anchor vocabularies for scoring and sampling, while Hydra-MDP~\cite{li2024hydramdp} and WoTE~\cite{li2025wote} incorporate multi-target rule distillation and online BEV world models to improve trajectory evaluation; however, discrete vocabulary planners remain limited by the trade-off between anchor density and runtime cost. Continuous generative planners avoid action-space discretization: whereas standard visuomotor diffusion policies~\cite{chi2025diffusionpolicy} require dozens of denoising steps, DiffusionDrive~\cite{liao2025diffusiondrive} introduces truncated anchor diffusion for two-step real-time generation, ResAD~\cite{zheng2026resad} models normalized residual diffusion, and GoalFlow~\cite{xing2025goalflow} and DistillDrive~\cite{yu2025distilldrive} adopt goal-guided flow matching and multi-source distillation. Subsequent extensions to truncated diffusion largely rely on external supervision, auxiliary scorers, or post-training rollouts---including hard-negative imitation (BeyondDrive~\cite{wang2026beyonddrive}), augmented external Transformer re-scoring~\cite{li2026versatile}, counterfactual world-model RL (AD-R1~\cite{yan2026adr1}), group RL post-training (DiffusionDriveV2~\cite{zou2025diffusiondrivev2}), and reactive simulation data scaling (SimScale~\cite{tian2026simscale}). Orthogonal to external scorers, world models, RL, or synthetic data, our work directly addresses representation interference and shared-layer gradient conflict within the truncated diffusion decoder itself.

\subsection{Efficient Sparse Mixture-of-Experts and Beyond-Scaling Adaptation}
\label{sec:rel_moe}

Sparse Mixture-of-Experts (MoE) architectures scale representational capacity via conditional computation without proportionally increasing active FLOPs: from Top-1 routing in Switch Transformers~\cite{fedus2022switch} to isolating shared experts alongside fine-grained routed experts in DeepSeekMoE~\cite{dai2024deepseekmoe}. In parallel, parameter-efficient adaptation methods freeze pretrained backbones and inject zero-initialized residual branches---such as low-rank adapters in LoRA~\cite{hu2022lora} and zero-initialized conditional branches for diffusion models in ControlNet~\cite{zhang2023controlnet}---preserving pretrained behavior at initialization while reducing training cost.

In autonomous driving, foundation-model planners such as DriveVLM~\cite{tian2025drivevlm}, as well as VLA-based MoE planners such as DriveMoE~\cite{yang2026drivemoe} and WAM-Diff~\cite{xu2025wamdiff}, leverage billion-parameter vision-language backbones, skill routing, or online RL to strengthen semantic reasoning and long-tail generalization; however, their large memory footprints and inference latencies leave a substantial efficiency gap for real-time onboard deployment (motivating slow--fast dual-system hybrids in DriveVLM~\cite{tian2025drivevlm}). Compact driving MoE planners instead operate on lightweight perception backbones, but typically aggregate upstream experts back into a single query (ExpertAD~\cite{jiang2026expertad}), stack homogeneous FFN experts inside discrete anchor scorers or autoregressive decoders (TrajMoE~\cite{xing2025trajmoe}, ARTEMIS~\cite{feng2026artemis}), or decouple coordinate axes (D$^3$-MoE~\cite{feng2026d3moe}). Adopting a complementary beyond-scaling design, \method{} keeps a lightweight perception backbone frozen and adapts a compact two-step diffusion decoder with a warm-started shared base and four zero-initialized \emph{heterogeneous} behavior experts receiving task-selective scene features under Top-2 routing, achieving real-time behavioral specialization without skill labels, VLA backbones, or online RL.

\subsection{Multi-Task Gradient Coordination}
\label{sec:rel_mtl}

Gradient interference on shared network parameters has motivated a variety of multi-task optimization methods, including pairwise orthogonal projection in PCGrad~\cite{yu2020pcgrad}, mean-centered trust-region alignment in CAGrad~\cite{liu2021cagrad}, scale-invariant Nash bargaining in Nash-MTL~\cite{navon2022nashmtl}, and Gramian whitening in Aligned-MTL~\cite{senushkin2023alignedmtl}. These general-purpose solvers seek a symmetric compromise or preference-weighted balance across all tasks. In multi-branch MoE planning, however, the router-fused primary branch anchors the shared denoising representation, drives inter-layer waypoint refinement, and serves as the standalone output in single-branch inference, while auxiliary behavior branches specialize residual maneuvers; enforcing a symmetric compromise pulls the primary fused representation toward conservative or suboptimal auxiliary branches. \anchorgrad{} instead centers both relative norm bounds and trust-region coordination directly on the primary fused gradient, resolving shared-layer conflicts while preserving primary-task fidelity. Moreover, because \anchorgrad{} operates exclusively during training with a provable primary-alignment lower bound (Proposition~\ref{prop:fidelity}), it resolves multi-branch optimization conflicts without adding any inference latency or memory overhead at deployment.

\section{Method}
\label{sec:method}

\subsection{Preliminaries and Overall Framework}
\label{sec:prelim}

\paragraph{Task Formulation and Truncated Diffusion.}
End-to-end autonomous driving takes single-frame multi-view camera images $I_{\text{cam}}$, LiDAR bird's-eye-view (BEV) features $I_{\text{lidar}}$, and an 8-D ego kinematic state $s_{\text{ego}}$ as input to predict an $H$-step future ego trajectory $\tau = \{(x_h,\allowbreak y_h,\allowbreak \psi_h)\}_{h=1}^{H}$ over a $4.0\,\text{s}$ horizon at $0.5\,\text{s}$ intervals ($H{=}8$ waypoints encoding planar coordinates and heading). To balance multimodal expressiveness and real-time inference, truncated diffusion~\cite{liao2025diffusiondrive} centers forward Gaussian corruption around $N{=}20$ $K$-means prior trajectory anchors $\mathcal{A}=\{a_i\}_{i=1}^N$ clustered from the training set. Sampling a diffusion timestep $t \sim \mathcal{U}\{0,\dots,49\}$ from a truncated schedule of length $T_{\text{trunc}}{=}50$, forward anchor corruption is defined as
\begin{equation}
  \tau_i^{(t)} = \sqrt{\bar{\alpha}_t}\,a_i + \sqrt{1 - \bar{\alpha}_t}\,\epsilon_i, \quad \epsilon_i \sim \mathcal{N}(\mathbf{0}, \mathbf{I}),
  \label{eq:trunc_diff}
\end{equation}
where $\bar{\alpha}_t$ denotes the cumulative noise schedule coefficient. At inference, noisy trajectories are initialized at $t_{\text{init}}{=}8$ and denoised in two DDIM steps ($k \in \{10, 0\}$) to recover clean trajectory predictions.

\begin{figure}[t]
  \centering
  \includegraphics[width=\textwidth]{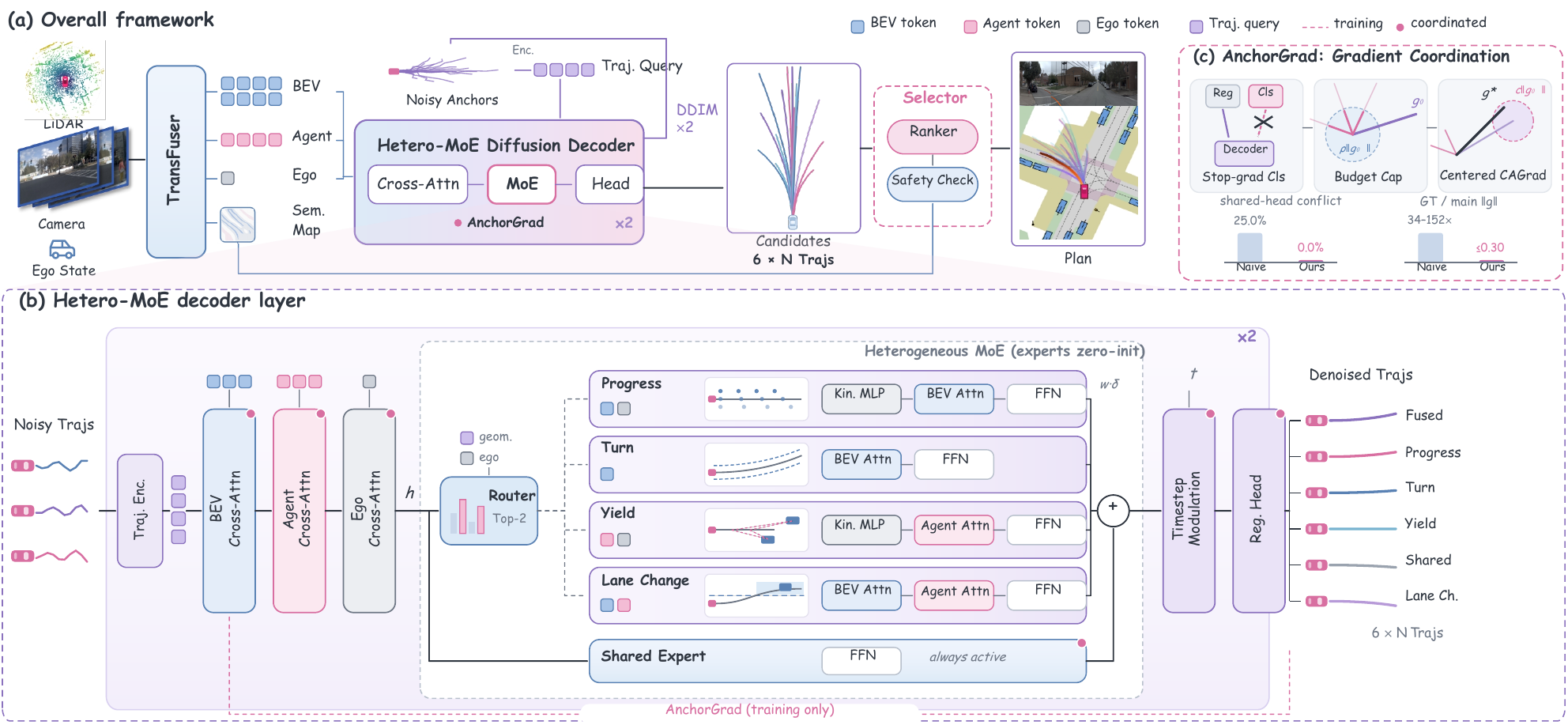}
  \caption{\textbf{Overall architecture of \method{}.} (a) \emph{Overall pipeline}: A frozen ResNet-34 TransFuser backbone encodes multi-modal inputs once. The two-layer \emph{Hetero-MoE Decoder} generates six trajectory pools in a single two-step DDIM pass, sharing the first denoising step across all branches. A frozen Ranker and $0.25\,\text{m}$ Safety Check select the executed trajectory. (b) \emph{Hetero-MoE layer}: a warm-started shared base outputs $h_{\text{sh}}$, aggregates four zero-initialized heterogeneous behavior expert residuals via per-trajectory Top-2 routing, and decodes $6\times N$ trajectories in parallel at terminal step $k{=}0$. (c) \emph{\anchorgrad{}}: used only during training, applying stop-gradient classification decoupling, relative norm capping, and primary-centered trust-region coordination.}
  \Description{Architecture diagram of MoEAD showing (a) the overall frozen ResNet-34 TransFuser trunk and 2-step Hetero-MoE diffusion pipeline with Selector, (b) internal structure of a Hetero-MoE decoder layer with Progress, Turn, Yield, and Lane Change experts plus Shared Expert and Top-2 router, and (c) training-only AnchorGrad three-step gradient coordination.}
  \label{fig:arch}
\end{figure}

\paragraph{Overall Architecture.}
Fig.~\ref{fig:arch}a shows the overall \method{} pipeline. To keep perception capacity fixed across comparisons, we use a frozen pretrained ResNet-34 TransFuser backbone~\cite{chitta2023transfuser,liao2025diffusiondrive} that encodes multi-modal sensor inputs once per frame into a spatial BEV feature map $F_{\text{bev}} \in \mathbb{R}^{256\times 32\times 32}$ (plus 64 coarse BEV tokens), dynamic agent queries $Q_{\text{ag}} \in \mathbb{R}^{30\times 256}$, an ego query $Q_{\text{ego}} \in \mathbb{R}^{1\times 256}$, an ego status embedding $e_{\text{st}} \in \mathbb{R}^{1\times 256}$, and a $0.25\,\text{m/px}$ 7-channel BEV semantic map $M_{\text{sem}} \in \mathbb{R}^{7\times 128\times 256}$. Conditioned on these features, our trainable 2-layer \textbf{Hetero-MoE Decoder} (12.56M parameters) performs two denoising steps and decodes 6 behavior trajectory pools ($6\times 20{=}120$ candidates) in parallel at layer 2 of terminal step $k{=}0$, followed by a frozen Trajectory Ranker and a $0.25\,\text{m}$ BEV semantic footprint check (Safety Check) to select the output trajectory. During training, our asymmetric gradient coordinator \textbf{\anchorgrad{}} (Fig.~\ref{fig:arch}c) coordinates multi-branch updates on shared layers without adding any inference cost.

\subsection{Hetero-MoE Diffusion Decoder Layer}
\label{sec:decoder}

Each decoder layer $\ell \in \{1, 2\}$ (Fig.~\ref{fig:arch}b) combines a warm-started shared base with four parallel zero-initialized heterogeneous behavior experts. For iterative spatial refinement, planar waypoints predicted by layer 1 are detached via the stop-gradient operator $\operatorname{sg}(\cdot)$ and passed as reference coordinates to layer 2, \ie, $\tau^{(t),(2)} = \operatorname{sg}(\hat{\tau}^{\text{opt},(1)}_{xy})$.

\subsubsection{Warm-Started Shared Base}
Given noisy planar waypoints $\tau^{(t)} \in \mathbb{R}^{N\times H\times 2}$ and anchor positional query embeddings $q \in \mathbb{R}^{N\times 256}$, each decoder layer retains the cascaded attention pathway of DiffusionDrive~\cite{liao2025diffusiondrive} so pretrained weights can be loaded directly:
\begin{align}
  h_{\text{bev}} &= \operatorname{BEVAttn}(q, \tau^{(t)}, F_{\text{bev}}), \nonumber \\
  h_{\text{ag}} &= \operatorname{LN}\!\big(h_{\text{bev}} + \operatorname{AgentAttn}(h_{\text{bev}}, Q_{\text{ag}})\big), \nonumber \\
  h_{\text{sh}} &= \operatorname{LN}\!\Big(\operatorname{FFN}_{\text{sh}}\!\big(\operatorname{LN}(h_{\text{ag}} + \operatorname{EgoAttn}(h_{\text{ag}}, Q_{\text{ego}}))\big)\Big),
  \label{eq:shared_base}
\end{align}
where $\operatorname{LN}(\cdot)$ denotes layer normalization, $\operatorname{BEVAttn}$ is trajectory-conditioned deformable spatial cross-attention, and $\operatorname{AgentAttn}$ and $\operatorname{EgoAttn}$ denote cross-attention over dynamic agent queries and the ego query, respectively.

\subsubsection{Heterogeneous Behavior Experts with Selective Feature Inputs}
Denoting the post-norm residual FFN block of expert $e \in \{1,\dots,4\}$ by $\widetilde{\operatorname{FFN}}_e(x) \triangleq\allowbreak \operatorname{LN}(x + \operatorname{FFN}_e(x))$, each expert receives only task-relevant scene inputs and ends with a zero-initialized linear projection ($W_e^{\text{zero}}{=}\mathbf{0},\allowbreak b_e^{\text{zero}}{=}\mathbf{0}$) to prevent cross-behavior feature interference while preserving the pretrained baseline behavior at initialization. Consequently, $\delta_e{=}\mathbf{0}$ at the start of training, ensuring exact functional equivalence with the warm-started baseline at Epoch 0. For candidate $i$ with waypoints $p_{1:H}=\tau_i^{(t)}$ ($p_0=\mathbf{0}$), the four experts are designed as follows:
\begin{itemize}
  \item \textbf{Progress Expert (BEV and ego status; without agent tokens):} Longitudinal progression requires looking ahead along the drivable corridor while accounting for current ego motion. We scale waypoints forward into 24 lookahead sampling points $\mathcal{P}_{\text{prog}} = [p_{1:H},\allowbreak\, 1.15p_{1:H},\allowbreak\, 1.30p_{1:H}]$ and add 17-D longitudinal kinematic features $\psi_{\text{kin}}^{\text{long}}(\tau_i^{(t)})$ and projected ego status $\psi_{s,1}(e_{\text{st}})$ to form $\tilde{h}_1 = h_{\text{sh}} + \psi_{\text{kin}}^{\text{long}}(\tau_i^{(t)}) + \psi_{s,1}(e_{\text{st}})$:
  \begin{equation}
    \delta_1 = W_1^{\text{zero}}\,\widetilde{\operatorname{FFN}}_1\!\Big(\operatorname{LN}\!\big(\operatorname{BEVAttn}(\tilde{h}_1, \mathcal{P}_{\text{prog}}, F_{\text{bev}})\big)\Big).
    \label{eq:e_prog}
  \end{equation}
  \item \textbf{Turn Expert (BEV geometry only; without agent or status inputs):} Curve negotiation and intersection turning depend primarily on road curvature and lane boundaries. We offset each waypoint symmetrically along its unit tangent normal $\hat{\mathbf{n}}_h$ by $\delta_{\text{lat}}{=}1.5\,\text{m}$ to form 24 bilateral boundary sampling points $\mathcal{P}_{\text{turn}} = [p_{1:H} + \delta_{\text{lat}}\hat{\mathbf{n}},\allowbreak\, p_{1:H},\allowbreak\, p_{1:H} - \delta_{\text{lat}}\hat{\mathbf{n}}]$ for road-edge feature aggregation:
  \begin{equation}
    \delta_2 = W_2^{\text{zero}}\,\widetilde{\operatorname{FFN}}_2\!\Big(\operatorname{LN}\!\big(\operatorname{BEVAttn}(h_{\text{sh}}, \mathcal{P}_{\text{turn}}, F_{\text{bev}})\big)\Big).
    \label{eq:e_turn}
  \end{equation}
  \item \textbf{Yield Expert (dynamic agents and ego status; without static BEV):} Decelerating and yielding depend on surrounding traffic participants' motion intent. Omitting static BEV features to avoid background clutter, this expert modulates $\tilde{h}_3 = \operatorname{LN}(h_{\text{sh}} + \psi_{\text{kin}}(\tau_i^{(t)}) + \psi_{s,3}(e_{\text{st}}))$ with 16-D trajectory kinematics and attends directly to dynamic agent queries $Q_{\text{ag}}$:
  \begin{equation}
    \delta_3 = W_3^{\text{zero}}\,\widetilde{\operatorname{FFN}}_3\!\Big(\operatorname{LN}\!\big(\tilde{h}_3 + \operatorname{AgentAttn}(\tilde{h}_3, Q_{\text{ag}})\big)\Big).
    \label{eq:e_yield}
  \end{equation}
  \item \textbf{Lane-Change Expert (BEV-to-agent cascaded attention):} Lane changing requires checking both target-lane geometry and inter-vehicle gaps. This expert first samples target-corridor BEV features $h_{\text{cor}} = \operatorname{LN}(\operatorname{BEVAttn}(h_{\text{sh}},\allowbreak \tau^{(t)}, F_{\text{bev}}))$ and then queries dynamic agent tokens $Q_{\text{ag}}$ to evaluate merging clearance:
  \begin{equation}
    \delta_4 = W_4^{\text{zero}}\,\widetilde{\operatorname{FFN}}_4\!\Big(\operatorname{LN}\!\big(h_{\text{cor}} + \operatorname{AgentAttn}(h_{\text{cor}}, Q_{\text{ag}})\big)\Big).
    \label{eq:e_lc}
  \end{equation}
\end{itemize}

\subsubsection{Per-Trajectory Top-2 Sparse Routing and Six-Branch Parallel Decoding}
To route trajectories without manual skill labels, we extract a 9-D geometric summary $\phi_{\text{geom}}(\tau_i^{(t)})$ from each candidate (terminal $(x,y)$, maximum lateral offset $\max|y|$, arc length, mean and delta speed, maximum and cumulative yaw, and maximum curvature) and compute per-trajectory Top-2 gating weights via a lightweight MLP router:
\begin{align}
  z_i &= \operatorname{MLP}_{\text{r}}\!\big([h_{\text{sh},i},\, \psi_g(\phi_{\text{geom}}(\tau_i^{(t)})),\, \psi_s(e_{\text{st}})]\big) + \epsilon, \nonumber \\
  w_i &= \operatorname{Softmax}\!\big(\operatorname{Top2Mask}(z_i)\big), \nonumber \\
  h_{\text{mix},i} &= h_{\text{sh},i} + \sum_{e=1}^{4} w_{i,e}\delta_{e,i},
  \label{eq:router}
\end{align}
where Gaussian noise $\epsilon \sim \mathcal{N}(\mathbf{0}, \sigma^2\mathbf{I})$ ($\sigma{=}0.1$) and Switch load-balancing loss $\mathcal{L}_{\text{bal}}$~\cite{fedus2022switch} are applied during training. Timestep adaptive layer normalization (AdaLN) and the shared regression head $\operatorname{Dec}(\cdot, e_t)$ decode planar offsets $\tau^{(t)} + \Delta\hat{x}_{xy}$ and bounded headings $\pi\tanh(\Delta\hat{\psi})$ from $h_{\text{mix}}$ to produce the primary \texttt{Fused} branch. At layer 2 of terminal step $k{=}0$, the shared head additionally decodes $h_{\text{sh}}$ and the four single-expert features $\{h_{\text{sh}}{+}\delta_e\}_{e=1}^{4}$ in parallel:
\begin{equation}
  \hat{\tau}^{\text{sh}} = \operatorname{Dec}(h_{\text{sh}}, e_t), \qquad
  \hat{\tau}^{(e)} = \operatorname{Dec}(h_{\text{sh}} + \delta_e, e_t), \quad e \in \{1,\dots,4\},
  \label{eq:multibranch}
\end{equation}
yielding $6\times 20 = 120$ multi-behavior candidate trajectories within one two-step denoising pass.

\subsection{Multi-Behavior Supervision and \texorpdfstring{\anchorgrad{}}{AnchorGrad}}
\label{sec:anchorgrad}

\subsubsection{Offline Simulator-Evaluated Multi-Behavior Targets}
For all 85,109 \texttt{navtrain} training scenes, we precompute an offline target bank storing 6 closed-loop simulator-evaluated reference variants per prior anchor (the base DiffusionDrive rollout $j{=}0$ plus 5 single-metric residual reference trajectories). Using the NAVSIM sub-metrics---No at-fault Collisions (NC), Drivable Area Compliance (DAC), Time-to-Collision (TTC), Comfort (Comf.), and Ego Progress (EP)---we define the collision-free, on-road feasible set $\mathcal{F}=\{j : \text{NC}_j{\ge}0.99 \land \text{DAC}_j{\ge}0.99\}$. Each branch selects per-anchor targets $(\tau^{\star,b}, s^{\star,b})$ matching its role: \texttt{Fused} maximizes overall $\text{PDMS}_j$; \texttt{Shared} tracks base rollout $j{=}0$; \texttt{Progress} maximizes arc length and $\text{EP}_j$ within $\mathcal{F}$; \texttt{Turn} prioritizes $2\,\text{DAC}_j{+}\text{NC}_j$ with low curvature; \texttt{Yield} maximizes $2\,\text{TTC}_j{+}1.2\,\text{PDMS}_j$ within $\mathcal{F}$; and \texttt{Lane Change} rewards feasible lateral clearance $\min(d_{\text{lat},j},2.5)$ together with $\text{PDMS}_j$ and $\text{TTC}_j$ (exact formulas in Appendix~\ref{app:targets}). Each branch minimizes temperature-weighted soft $L_1$ regression ($\tau_{\text{reg}}{=}0.12$):
\begin{equation}
  \mathcal{L}_{\text{reg}}(\hat{\tau}, \tau^\star, s^\star) = \sum_{i=1}^{N} \operatorname{Softmax}\!\left(\frac{s^\star}{\tau_{\text{reg}}}\right)_i \cdot \frac{1}{3H}\sum_{h=1}^{H}\Big(\|\hat{p}_{i,h}-p^\star_{i,h}\|_1 + |\operatorname{wrap}(\hat{\psi}_{i,h}-\psi^\star_{i,h})|\Big),
  \label{eq:reg_loss}
\end{equation}
where $\operatorname{wrap}(\cdot)$ maps angle differences into $[-\pi, \pi)$.

\subsubsection{Classification Decoupling and Four-Group Parameter Partitioning}
In multi-branch training, discrete anchor classification gradients oppose continuous regression gradients on 61\%--100\% of batches, while human GT imitation gradient norms exceed behavior regression gradients by 34$\times$--152$\times$. We therefore apply stop-gradient decoupling $c =\allowbreak \operatorname{MLP}_{\text{cls}}(\operatorname{sg}(h_{\text{mod}}))$ to the classification head, split the GT diffusion loss into $\mathcal{L}_{\text{gt-cls}}$ and $\mathcal{L}_{\text{gt-reg}}$, and partition trainable decoder parameters into four disjoint groups (Fig.~\ref{fig:arch}c):
\begin{enumerate}
  \item \textbf{Classification head $\Theta_{\text{cls}}$:} updated solely by $0.5\,\mathcal{L}_{\text{cls-pdms}} + 0.5\,\mathcal{L}_{\text{gt-cls}}$ ($\tau_{\text{cls}}{=}0.08$, with GT distance tie-breaking $-0.005\|\tau^{\star,\text{opt}}_{xy}-\tau^{\text{gt}}_{xy}\|_2$);
  \item \textbf{Behavior experts and router $\Theta_{\text{exp}}$:} updated directly by $\mathcal{L}_{\text{opt}} + \sum_{e=1}^{4} 0.6\,\mathcal{L}_e + 0.01\,\mathcal{L}_{\text{bal}} + 0.02\,\mathcal{L}_{\text{gt-reg}}$;
  \item \textbf{Shared base $\Theta_{\text{base}}$} (cross-attention and FFN) and \textbf{(4) shared output head $\Theta_{\text{reg}}$} (timestep AdaLN and regression head): two shared parameter groups receiving 6 regression objectives: primary fused $\mathcal{L}_0 = \mathcal{L}_{\text{opt}} + 0.2\,\mathcal{L}_{\text{sh}}$ (gradient $g_0$), four expert objectives $\mathcal{L}_{1:4} = 0.6\,\mathcal{L}_e$, and human GT regression $\mathcal{L}_5 = 0.5\,\mathcal{L}_{\text{gt-reg}}$, coordinated independently on each group by \anchorgrad{}.
\end{enumerate}

\subsubsection{Asymmetric Primary-Centered Coordination (\anchorgrad{})}
For each shared group $\Theta_s \in \{\Theta_{\text{base}},\allowbreak \Theta_{\text{reg}}\}$, \anchorgrad{} resolves norm imbalance and directional conflict in two steps:

\emph{Step 1 (Relative Norm Budget Cap).} Using the primary gradient norm $\|g_0\|_2$ as reference, auxiliary gradients are rescaled to satisfy relative norm bounds ($\rho_{1:4}{=}0.65, \rho_5{=}0.30$):
\begin{equation}
  \tilde{g}_0 = g_0, \qquad
  \tilde{g}_m = g_m \cdot \min\!\left(1,\, \frac{\rho_m\|g_0\|_2}{\|g_m\|_2 + \varepsilon}\right), \quad m \in \{1,\dots,5\},
  \label{eq:budget_cap}
\end{equation}
where $\varepsilon > 0$ is a small constant for numerical stability.

\emph{Step 2 (Primary-Centered Trust-Region Coordination).} Whereas CAGrad~\cite{liu2021cagrad} centers its trust region on the mean gradient across all tasks, we center a trust ball of radius $c\|g_0\|_2$ (default $c{=}0.5$) directly on the primary gradient $g_0$ and maximize worst-case inner-product alignment over all 6 capped task gradients:
\begin{equation}
  g^* = \arg\max_{\|g - g_0\|_2 \le c\|g_0\|_2} \;\min_{m \in \{0,\dots,5\}} \langle g, \tilde{g}_m \rangle.
  \label{eq:cagrad_primal}
\end{equation}
With the $6\times 6$ Gram matrix $G_{ij}=\langle \tilde{g}_i, \tilde{g}_j \rangle$, minimax duality reduces Eq.~\eqref{eq:cagrad_primal} to a convex optimization problem on the 6-D simplex $\Delta^6$, solved in 30 projected-gradient steps:
\begin{align}
  \lambda^* &= \arg\min_{\lambda \in \Delta^6}\!\Big(\lambda^\top G_{:,0} + c\|g_0\|_2\sqrt{\lambda^\top G\lambda + \varepsilon^2}\Big), \nonumber \\
  g^* &= g_0 + \frac{c\|g_0\|_2}{\max(\|g_{\lambda^*}\|_2, \varepsilon)}\,g_{\lambda^*}, \quad g_{\lambda^*} = \sum_{m=0}^{5}\lambda_m^*\tilde{g}_m.
  \label{eq:cagrad_dual}
\end{align}

\begin{proposition}[Primary Gradient Fidelity Guarantee]
\label{prop:fidelity}
For any non-zero primary gradient $g_0 \neq \mathbf{0}$ and trust-region radius $c \in (0, 1)$, the coordinated gradient $g^*$ in Eqs.~\eqref{eq:cagrad_primal}--\eqref{eq:cagrad_dual} satisfies
\begin{equation}
  \cos(g^*, g_0) \ge \sqrt{1 - c^2}.
  \label{eq:fidelity_bound}
\end{equation}
\end{proposition}
\begin{proof}
Let $d = g^* - g_0$; from Eq.~\eqref{eq:cagrad_dual}, $\|d\|_2 = r\|g_0\|_2$ with $r \in [0, c] \subset [0, 1)$. Orthogonal decomposition $d = \alpha g_0 + d_\perp$ with $\langle d_\perp, g_0\rangle{=}0$ and $\alpha^2 + \|d_\perp\|_2^2/\|g_0\|_2^2 = r^2$ gives $1+\alpha \ge 1-r > 0$ and $\cos(g^*, g_0) = (1+\alpha)/\sqrt{1+2\alpha+r^2}$. Differentiating with respect to $\alpha \in [-r, r]$ shows that the unique minimum occurs at $\alpha = -r^2$, giving $\cos(g^*, g_0) \ge \sqrt{1-r^2} \ge \sqrt{1-c^2}$.
\end{proof}

At $c{=}0.5$, Proposition~\ref{prop:fidelity} guarantees $\cos(g^*, g_0) \ge \sqrt{3}/2 \approx 0.866$ at every update step (empirically 0.90--0.92). While the trust-region minimax program guarantees primary-gradient alignment rather than universal non-negativity against arbitrarily opposed auxiliary gradients, it maximizes worst-case task alignment within the trust ball and empirically keeps shared-head negative-cosine conflict at 0.00\% at Epochs 0 and 20 (below 0.02\% averaged over training). Algorithm~\ref{alg:train} summarizes the single-step training loop.

\begin{algorithm}[htbp]
\DontPrintSemicolon
\caption{Single-Step \method{} Training with \anchorgrad{}}
\label{alg:train}
\KwIn{Multi-modal sensor observations, offline multi-behavior targets $\{(\tau^{\star,b}, s^{\star,b})\}$, human GT trajectory $\tau^{\text{gt}}$}
Extract scene features $\{F_{\text{bev}}, Q_{\text{ag}}, Q_{\text{ego}}, e_{\text{st}}\}$ from the frozen TransFuser backbone.\;
Sample diffusion step $t \sim \mathcal{U}\{0,\dots,49\}$, corrupt anchors $\mathcal{A}$ via Eq.~\eqref{eq:trunc_diff}, and decode 6 branches plus detached logits $c$.\;
Compute classification loss $\mathcal{L}_{\text{cls-tot}}$, expert loss $\mathcal{L}_{\text{exp-tot}}$, and 6 regression losses $\{\mathcal{L}_0, \dots, \mathcal{L}_5\}$; backpropagate on $\Theta_{\text{cls}}$ and $\Theta_{\text{exp}}$.\;
\For{each shared parameter group $\Theta_s \in \{\Theta_{\text{base}}, \Theta_{\text{reg}}\}$}{
  Compute and aggregate per-task gradients $\{g_0, \dots, g_5\}$ on $\Theta_s$ across workers; apply norm capping via Eq.~\eqref{eq:budget_cap}.\;
  Solve the $6\times 6$ dual simplex program in Eq.~\eqref{eq:cagrad_dual} for primary-aligned gradient $g^*$.\;
}
Assign coordinated gradients to $\Theta_{\text{base}}$ and $\Theta_{\text{reg}}$, clip global gradient norm to $1.0$, and step AdamW.\;
\end{algorithm}

\subsection{Inference, Frozen Ranker, and Semantic Footprint Safety Check}
\label{sec:inference}

At inference, \anchorgrad{} and router noise are disabled. Alongside \textbf{Native} mode---which follows DiffusionDrive by selecting the top-confidence trajectory among the 20 \texttt{Fused} plans---full \method{} uses a lightweight \textbf{Selector} combining a frozen \textbf{Trajectory Ranker} with a \textbf{$0.25\,\text{m}$ Safety Check}. The Trajectory Ranker is a 1-layer, 4-head cross-attention critic ($d{=}128$, 435K parameters) that scores 40-D trajectory encodings against 64 coarse BEV tokens, 30 dynamic agent tokens, and ego status via $S_{\text{Ranker}}(\tau)=\hat{p}_{\text{NC}}\hat{p}_{\text{DAC}}(5\hat{p}_{\text{TTC}}+2\hat{p}_{\text{Comf}}+5\hat{p}_{\text{EP}})/12$; pretrained once on \texttt{navtrain}, it is kept frozen across all baselines and ablations. Because the standalone \texttt{Progress} branch omits dynamic agent inputs, the coarse-BEV Ranker can occasionally favor overly aggressive progression plans in dense traffic. Guided by held-out validation results, we exclude the 20 standalone \texttt{Progress} plans from the candidate pool---while keeping the \texttt{Progress} expert active inside the \texttt{Fused} branch via Top-2 routing---forming the 100-candidate \textbf{\texttt{SafeBank-100}} pool (validation details in Appendix~\ref{app:targets}).

In addition, because coarse Ranker BEV tokens ($\sim$$4\,\text{m/token}$) lack sub-meter boundary resolution, we reuse the frozen backbone's $0.25\,\text{m/px}$ BEV semantic probabilities $P_{\text{sem}} =\allowbreak \operatorname{Softmax}(M_{\text{sem}})$ without extra parameters. Projecting the ego vehicle's four bounding-box corners $\{(3.90,\pm 1.15),\allowbreak (-1.10,\pm 1.15)\}\allowbreak\,\text{m}$ and center $(1.40, 0)\,\text{m}$ across all $H{=}8$ predicted waypoints gives worst-case drivable compliance $p_{\text{driv}}(\tau) =\allowbreak 1 -\allowbreak \max_{h,j}(P_{\text{sem},0}+P_{\text{sem},2})$, static obstacle clearance $p_{\text{obs}}(\tau) =\allowbreak 1 -\allowbreak \max_{h,j}P_{\text{sem},4}$, and lane-centerline alignment $p_{\text{cent}}(\tau) =\allowbreak \frac{1}{H}\sum_h P_{\text{sem},3}$:
\begin{equation}
  S_{\text{final}}(\tau) = S_{\text{Ranker}}(\tau)\,p_{\text{driv}}(\tau)^{\alpha_{\text{dac}}}\,p_{\text{obs}}(\tau)^{\alpha_{\text{obs}}}\big(1 + \beta_c p_{\text{cent}}(\tau)\big),
  \label{eq:safety_check}
\end{equation}
where $(\alpha_{\text{dac}}, \alpha_{\text{obs}}, \beta_c)=(0.02, 0.04, 0.02)$ are tuned once on 2,000 held-out validation scenes, and inference outputs $\arg\max_\tau S_{\text{final}}(\tau)$.

\section{Experiments}
\label{sec:experiments}

\subsection{Experimental Setup}
\label{sec:setup}

\paragraph{Dataset and Evaluation Metrics.}
We evaluate closed-loop planning on the real-world benchmark \textbf{NAVSIM v1.1}~\cite{dauner2024navsim}, comprising 85,109 \texttt{navtrain} training scenes, 18,179 held-out validation scenes, and 12,146 \texttt{navtest} test scenes. NAVSIM focuses on interactive driving scenarios with dynamic intent changes and runs non-reactive closed-loop simulation over a $4.0\,\text{s}$ horizon with a $10\,\text{Hz}$ LQR controller. The primary metric is the \textbf{Predictive Driver Model Score (PDMS)}~\cite{dauner2024navsim}, computed as the product of two safety multipliers---No at-fault Collisions (NC) and Drivable Area Compliance (DAC)---and a weighted average of Time-to-Collision (TTC), Comfort (Comf.), and Ego Progress (EP).

\paragraph{Implementation Details and Baselines.}
For fair comparison, all local baselines and \method{} variants share the same frozen ResNet-34 TransFuser perception backbone (56.49M parameters) and frozen Trajectory Ranker (435K parameters). We train the 2-layer heterogeneous MoE decoder (12.56M parameters) for 20 epochs on 4 GPUs with AdamW (total batch size 128; learning rates $2{\times}10^{-4}$ for MoE experts/router and $4{\times}10^{-5}$ for warm-started shared layers, weight decay $10^{-4}$, gradient norm clip $1.0$; full hyperparameters in Appendix~\ref{app:hyperparams}). Alongside 1-draw (20 candidates) and 6-draw (120 candidates) \texttt{DiffusionDrive + Ranker} baselines, we evaluate a parameter-matched Homogeneous MoE, multi-task gradient optimization baselines (trained on the same offline target bank), and an External Multi-Expert ensemble combining official DiffusionDrive with 5 separate single-metric residual decoders (6 decoders totaling 25.4M decoder parameters, producing 120 candidates scored by the same frozen Ranker). Checkpoint selection (Epoch 19 by validation $L_1$ error) and selector calibration are conducted on the held-out validation split. Single-frame latency and peak memory are benchmarked at batch size 1 on a single NVIDIA RTX PRO 6000 GPU.

\subsection{Main Results on NAVSIM \texttt{navtest}}
\label{sec:main_results}

Table~\ref{tab:main} compares \method{} against representative planners across all 12,146 \texttt{navtest} scenes, highlighting three main observations:

\paragraph{State-of-the-Art Performance on an Aligned ResNet-34 Backbone.}
Using a \textbf{frozen single-frame ResNet-34} backbone without online RL, world models, or synthetic data, \method{} reaches \textbf{90.04 PDMS}, setting a new \textbf{state of the art among RL-free DiffusionDrive-based planners} and outperforming end-to-end trained DiffusionDrive (\textbf{+1.95 PDMS}), WoTE (+1.74 PDMS), and ResAD (\textbf{+1.24 PDMS}). Within the same ResNet-34 DiffusionDrive lineage, \method{} also surpasses recent methods based on hard-negative imitation (BeyondDrive~\cite{wang2026beyonddrive}, 89.2), versatile-sample external Transformer re-scoring~\cite{li2026versatile} (89.5), and counterfactual world-model RL post-training (AD-R1~\cite{yan2026adr1}, 89.8). These gains come from concurrent improvements in road-boundary compliance and driving progress: relative to our local DiffusionDrive reproduction, \method{} improves DAC by 1.47 points to 97.72 and EP by 3.45 points to 85.68.

\paragraph{Heterogeneous Expert Decoding vs.\ Multi-Draw Resampling and Multi-Decoder Ensembling.}
Even in Native mode without the Ranker or Safety Check, \method{} improves base DiffusionDrive from 88.09 to 88.55 PDMS (+0.46) with 100.00 comfort. When paired with the frozen Selector and using only 20 primary fused candidates, \method{}-20 reaches 89.69 PDMS (89.60 without Safety Check; Table~\ref{tab:ablation_inc}), outperforming the 6-decoder, 120-candidate External Multi-Expert ensemble (89.39 PDMS) with one-sixth the candidates and less than half the decoder parameters. By contrast, expanding monolithic DiffusionDrive to 120 candidates via 6-draw resampling lowers PDMS from 88.88 to 88.80.

\paragraph{Beyond-Scaling Accuracy--Efficiency Trade-Off Compared with Heavier Backbones and VLA MoEs.}
With supervised training of only a 12.56M decoder atop a frozen ResNet-34 backbone, \method{} (90.04 PDMS) approaches heavier VoVNet-99 end-to-end planners (90.3--90.6 PDMS). Compared with the 8.4B VLA MoE planner WAM-Diff without online RL (86.6 PDMS), \method{} gains 3.44 PDMS while running two orders of magnitude ($167\times$) faster in Table~\ref{tab:runtime}. This ratio compares only the timings across two configurations, WAM-Diff at its default reduced precision (4,256.6\,ms) and \method{} in eager FP32 (25.5\,ms). WAM-Diff reports 86.6 PDMS without online GSPO and 91.0 with it~\cite{xu2025wamdiff}. The WAM-Diff checkpoint used for timing is unconfirmed, so we cannot attribute that latency to the RL-free model.

\begin{table}[t]
  \centering
  \caption{\textbf{Closed-loop planning comparison on all 12,146 NAVSIM v1.1 \texttt{navtest} scenes.} Methods are grouped into published ResNet-34 planners, aligned local baselines (sharing the same frozen ResNet-34 backbone and frozen 435K Ranker), \method{} variants, and cross-paradigm references (heavier vision backbones, online RL, or billion-parameter VLA models). \best{Bold} and \second{underline} denote the best and second-best results among aligned ResNet-34 methods.}
  \label{tab:main}
  \setlength{\tabcolsep}{2.8pt}
  \resizebox{\textwidth}{!}{%
  \begin{tabular}{@{}lccccccccc@{}}
    \toprule
    Method & Venue & Backbone & \#Cand. & NC $\uparrow$ & DAC $\uparrow$ & TTC $\uparrow$ & Comf. $\uparrow$ & EP $\uparrow$ & \textbf{PDMS} $\uparrow$ \\
    \midrule
    \rowcolor{subheadbg}\multicolumn{10}{l}{\textit{Published ResNet-34 methods (end-to-end trained)}} \\
    UniAD~\cite{hu2023uniad} & CVPR'23 & R34 & 1 & 97.8 & 91.9 & 92.9 & 100.0 & 78.8 & 83.4 \\
    TransFuser~\cite{chitta2023transfuser} & TPAMI'23 & R34 & 1 & 97.7 & 92.8 & 92.8 & 100.0 & 79.2 & 84.0 \\
    PARA-Drive~\cite{weng2024paradrive} & CVPR'24 & R34 & 1 & 97.9 & 92.4 & 93.0 & 99.8 & 79.3 & 84.0 \\
    Hydra-MDP~\cite{li2024hydramdp} & arXiv'24 & R34 & 8192 & 98.3 & 96.0 & 94.6 & 100.0 & 78.7 & 86.5 \\
    GoalFlow~\cite{xing2025goalflow} & CVPR'25 & R34 & 256 & 98.3 & 93.8 & 94.3 & 100.0 & 79.8 & 85.7 \\
    DistillDrive~\cite{yu2025distilldrive} & ICCV'25 & R34 & 20 & 98.1 & 94.6 & 93.6 & 100.0 & 81.0 & 86.2 \\
    ARTEMIS (MoE)~\cite{feng2026artemis} & RA-L'26 & R34 & 1 & 98.3 & 95.1 & 94.3 & 100.0 & 81.4 & 87.0 \\
    WoTE~\cite{li2025wote} & ICCV'25 & R34 & 256 & \best{98.5} & 96.8 & \best{94.9} & 99.9 & 81.9 & 88.3 \\
    DiffusionDrive~\cite{liao2025diffusiondrive} & CVPR'25 & R34 & 20 & 98.2 & 96.2 & 94.7 & \best{100.0} & 82.2 & 88.1 \\
    ResAD~\cite{zheng2026resad} & CVPR'26 & R34 & 200 & 98.0 & 97.5 & 94.1 & \best{100.0} & 83.3 & 88.8 \\
    BeyondDrive~\cite{wang2026beyonddrive} & ECCV'26 & R34 & 20 & 98.2 & 97.4 & \second{94.8} & \best{100.0} & 83.4 & 89.2 \\
    \midrule
    \rowcolor{subheadbg}\multicolumn{10}{l}{\textit{Aligned local baselines (shared frozen R34 backbone \& frozen 435K Ranker)}} \\
    DiffusionDrive (local native repro.) & CVPR'25 & Frozen R34 & 20 & 98.23 & 96.25 & 94.75 & 99.98 & 82.23 & 88.09 \\
    DiffusionDrive + Ranker (1-draw) & Baseline & Frozen R34 & 20 & 98.12 & 97.01 & 93.72 & 99.98 & 84.29 & 88.88 \\
    DiffusionDrive + Ranker (6-draw) & Baseline & Frozen R34 & 120 & 98.09 & 96.92 & 93.63 & 99.97 & 84.34 & 88.80 \\
    External Multi-Expert (6 decoders) + Ranker & Baseline & Frozen R34 & 120 & 97.94 & 97.45 & 93.60 & 99.79 & 85.29 & 89.39 \\
    \midrule
    \rowcolor{subheadbg}\multicolumn{10}{l}{\textit{Ours (shared frozen R34 backbone, supervised training without RL)}} \\
    \method{} (Native, w/o Ranker/Safety, $z{=}0$) & Ours & Frozen R34 & 20 & 98.15 & 96.19 & 94.65 & \best{100.00} & 83.57 & 88.55 \\
    \method{}-20 (\texttt{Fused} only + Selector) & Ours & Frozen R34 & 20 & 98.06 & 97.46 & 93.90 & 99.98 & 85.52 & 89.69 \\
    \method{}-120 (All 6 branches + Selector) & Ours & Frozen R34 & 120 & 98.06 & \second{97.70} & 93.97 & 99.98 & \best{85.77} & \second{89.96} \\
    \rowcolor{rowhighlight}\textbf{\method{} (Full, \texttt{SafeBank-100} + Selector)} & \textbf{Ours} & \textbf{Frozen R34} & \textbf{100} & 98.11 & \best{97.72} & 94.20 & 99.98 & \second{85.68} & \best{90.04} \\
    \midrule
    \rowcolor{subheadbg}\multicolumn{10}{l}{\textit{Cross-paradigm references (heavier vision backbones, online RL, or billion-scale VLAs)}} \\
    GoalFlow~\cite{xing2025goalflow} / ResAD~\cite{zheng2026resad} & CVPR'25/'26 & V2-99 & 256 / 200 & 98.4 / 98.9 & 98.3 / 97.8 & 94.6 / 94.9 & 100.0 / 100.0 & 85.0 / 87.0 & \textit{90.3 / 90.6} \\
    DiffusionDriveV2 (+ online GRPO)~\cite{zou2025diffusiondrivev2} & arXiv'25 & R34 & 20 & 98.3 & 97.9 & 94.8 & 99.9 & 87.5 & \textit{91.2} \\
    WAM-Diff (w/o RL $\to$ + online GSPO)~\cite{xu2025wamdiff} & arXiv'25 & LLaDA-8.4B & 1 & 98.0 / 99.1 & 95.5 / 98.3 & 94.2 / 96.5 & 99.4 / 99.9 & 80.7 / 84.4 & \textit{86.6 / 91.0} \\
    \bottomrule
  \end{tabular}%
  }
  \par
  \parbox{\textwidth}{\raggedright\textit{Note:} \texttt{Selector} denotes the frozen 435K Trajectory Ranker combined with the $0.25\,\text{m}$ Safety Check (bare-Ranker ablations are reported in Table~\ref{tab:ablation_inc}).}
\end{table}

\subsection{Ablation Studies and Analysis}
\label{sec:ablations}

\subsubsection{Incremental Component Ablation and Expert Heterogeneity}
Table~\ref{tab:ablation_inc} shows the incremental gains from each component under the shared frozen backbone and Ranker. Before applying \texttt{SafeBank-100} or the $0.25\,\text{m}$ Safety Check, the Hetero-MoE Decoder trained with \anchorgrad{} already reaches 89.60 and 89.78 PDMS on the 20- and 120-candidate pools under the bare Ranker, outperforming 120-candidate \texttt{DiffusionDrive + Ranker} (88.80) by 0.98 PDMS. Applying candidate filtering via \texttt{SafeBank-100} (+0.09 PDMS, +0.33 TTC) and the $0.25\,\text{m}$ Safety Check (+0.17 PDMS, +0.17 DAC) further raises performance to \textbf{90.04 PDMS}.

\begin{table}[t]
  \centering
  \caption{\textbf{Incremental component ablation on \texttt{navtest}} under the shared frozen ResNet-34 backbone and frozen 435K Ranker (rows 4--5 sub-metrics correspond to the 120-candidate pool).}
  \label{tab:ablation_inc}
  \setlength{\tabcolsep}{5.6pt}
  \resizebox{\textwidth}{!}{%
  \begin{tabular}{lcccccc}
    \toprule
    Configuration & Pool Size & NC $\uparrow$ & DAC $\uparrow$ & TTC $\uparrow$ & EP $\uparrow$ & \textbf{PDMS} $\uparrow$ \\
    \midrule
    DiffusionDrive (local native reproduction) & 20 & 98.23 & 96.25 & 94.75 & 82.23 & 88.09 \\
    + Frozen Trajectory Ranker (1-draw) & 20 & 98.12 & 97.01 & 93.72 & 84.29 & 88.88 \\
    + Frozen Trajectory Ranker (6-draw) & 120 & 98.09 & 96.92 & 93.63 & 84.34 & 88.80 \\
    + Hetero-MoE Decoder (w/o \anchorgrad{}) & 20 / 120 & 98.02 & 97.47 & 93.62 & 85.55 & 89.24 / 89.59 \\
    + \anchorgrad{} (bare Ranker, w/o Safety) & 20 / 120 & 98.03 & 97.57 & 93.85 & \best{85.68} & 89.60 / 89.78 \\
    + \texttt{SafeBank-100} (validation-selected) & 100 & 98.08 & 97.55 & 94.18 & 85.56 & 89.87 \\
    \rowcolor{rowhighlight}\textbf{+ $0.25\,\text{m}$ Safety Check (Full \method{})} & \textbf{100} & \best{98.11} & \best{97.72} & \best{94.20} & \best{85.68} & \best{90.04} \\
    \bottomrule
  \end{tabular}%
  }
  \par
  \parbox{\textwidth}{\raggedright\textit{Note:} Comfort (Comf.) remains between 99.97 and 99.99 across all rows.}
\end{table}

\begin{table}[t]
  \centering
  \caption{\textbf{Comparison between homogeneous and heterogeneous MoE decoders:} parameter-matched Homogeneous 4$\times$FFN MoE vs.\ Heterogeneous \method{} trained for 20 epochs with identical multi-behavior targets and \anchorgrad{} (paired bare-Ranker evaluation, without Safety Check).}
  \label{tab:hom_vs_het}
  \setlength{\tabcolsep}{4.6pt}
  \resizebox{\textwidth}{!}{%
  \begin{tabular}{lccccccccc}
    \toprule
    Decoder Architecture & Params & Val L1 $\downarrow$ & 20c & 80c & 120c & NC & DAC & TTC & EP \\
    \midrule
    Homogeneous MoE (4$\times$FFN) & 13.10M & 0.1819 & 89.23 & 89.39 & 89.41 & 97.90 & 97.09 & 93.82 & 85.48 \\
    \rowcolor{rowhighlight}\textbf{Heterogeneous \method{} (Ours)} & \textbf{12.56M} & \textbf{0.1728} & \textbf{89.61} & \textbf{89.66} & \textbf{89.75} & \textbf{98.05} & \textbf{97.44} & \textbf{94.04} & \textbf{85.56} \\
    \bottomrule
  \end{tabular}%
  }
  \par
  \parbox{\textwidth}{\raggedright\textit{Note:} Sub-metrics (NC, DAC, TTC, EP) are reported on the 120-candidate pool; Comfort is 99.95 for Homogeneous MoE vs.\ \textbf{99.99} for \method{}. Tables~\ref{tab:hom_vs_het} and~\ref{tab:mtl} use the same fixed-noise paired evaluation protocol.}
\end{table}

To separate expert architecture from parameter count and supervision targets, Table~\ref{tab:hom_vs_het} compares a parameter-matched Homogeneous 4$\times$FFN MoE against Heterogeneous \method{}. Even with 4.3\% more trainable parameters (13.10M vs.\ 12.56M, FFN width 998 vs.\ 512) and identical multi-behavior targets and \anchorgrad{} optimization, Homogeneous MoE trails \method{} across all candidate pool sizes (20/80/120) and every sub-metric, yielding a +0.34 PDMS heterogeneous architecture gain on the matched 120-candidate pool (89.41 vs.\ 89.75; +0.27 to +0.38 across pools). This indicates that dedicated scene-feature inputs and behavior-specific spatial sampling or agent attention---rather than extra FFN capacity alone---drive effective expert specialization.

\subsubsection{Multi-Task Gradient Coordination}
\begin{figure}[t]
  \centering
  \includegraphics[width=\textwidth]{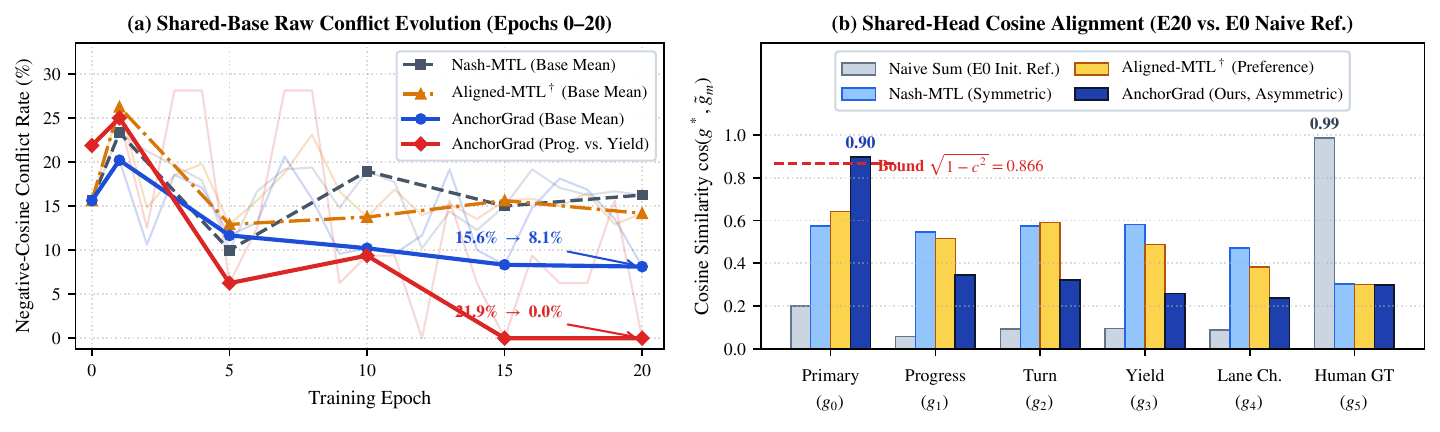}
  \caption{\textbf{Gradient conflict evolution and multi-task optimizer alignment.} (a) Shared-base raw gradient conflict rate over Epochs 0--20 (faint curves: per-epoch trajectory; bold markers: milestone audits): \anchorgrad{} reduces mean conflict from 15.6\% to 8.1\% and lowers opposing \emph{Progress vs.\ Yield} conflict from 21.9\% to 0.0\%. (b) Shared output-head cosine similarity across all 6 tasks, comparing Epoch-20 coordinated optimizers against the shared Epoch-0 uncoordinated Naive Sum reference (dominated by GT imitation at 0.99; counterfactual uncoordinated summation at Epoch 20 similarly yields 1.00 GT vs.\ 0.27 primary alignment): symmetric Nash-MTL and preference-weighted Aligned-MTL$^\dagger$ reduce primary alignment to 0.57--0.64, whereas \anchorgrad{} preserves 0.90 primary alignment (above the theoretical bound $\sqrt{1-c^2}=0.866$, Prop.~\ref{prop:fidelity}) while maintaining positive empirical alignment with all auxiliary branches.}
  \Description{Two-panel plot showing (a) training curves of shared-base negative-cosine gradient conflict rate over 20 epochs where AnchorGrad reduces mean conflict to 8.1 percent and Progress-versus-Yield conflict to 0.0 percent, and (b) bar chart of shared-head cosine similarity comparing Epoch-20 Nash-MTL, Aligned-MTL, and AnchorGrad against the Epoch-0 uncoordinated Naive Sum reference across Primary, Progress, Turn, Yield, Lane Change, and Human GT tasks.}
  \label{fig:grad}
\end{figure}

Table~\ref{tab:mtl} and Fig.~\ref{fig:grad} evaluate multi-task optimization on shared decoder parameters. At the shared Epoch-0 initialization, an uncoordinated weighted sum is dominated by high-norm human GT imitation gradients on the shared output head (cosine similarity 0.99), leaving weak alignment with both the primary \texttt{Fused} branch (0.20) and the four behavior branches (0.06--0.09) alongside 21.9\% primary negative-cosine updates (and 12.5\%--25.0\% across branches when evaluating an uncoordinated sum on converged Epoch-20 weights).

\begin{table}[t]
  \centering
  \caption{\textbf{Multi-task gradient coordination comparison} on shared-layer conflict rates, shared-head cosine alignment, and closed-loop \texttt{navtest} PDMS (paired bare-Ranker evaluation, without Safety Check).}
  \label{tab:mtl}
  \setlength{\tabcolsep}{3.2pt}
  \resizebox{\textwidth}{!}{%
  \begin{tabular}{lccccccc}
    \toprule
    Gradient Optimizer & \makecell{Base Raw Conflict\\(E0\,$\to$\,E20) $\downarrow$} & \makecell{Prog.\ vs.\ Yield\\(E0\,$\to$\,E20) $\downarrow$} & \makecell{Head Eff.\\Neg.\ Rate $\downarrow$} & \makecell{Shared-Head Update Cosine\\{[Prim., Prog., Turn, Yield, LC, GT]}} & Val L1 $\downarrow$ & \makecell{Native\\20c $\uparrow$} & \makecell{Ranker\\20c / 120c $\uparrow$} \\
    \midrule
    Naive Weighted Sum$^*$ & 15.6\%\,$\to$\,--- & 21.9\%\,$\to$\,--- & 21.9\%\,(E0)$^*$ & \texttt{[0.20, 0.06, 0.09, 0.09, 0.09, 0.99]}$^*$ & 0.1774 & 88.11 & 89.24 / 89.59 \\
    Nash-MTL~\cite{navon2022nashmtl} & 15.6\%\,$\to$\,16.3\% & 21.9\%\,$\to$\,6.3\% & 0.00\% & \texttt{[0.57, 0.55, 0.57, 0.58, 0.47, 0.30]} & \best{0.1642} & \best{88.52} & 89.32 / 89.58 \\
    Aligned-MTL$^\dagger$~\cite{senushkin2023alignedmtl} & 15.6\%\,$\to$\,14.2\% & 21.9\%\,$\to$\,9.4\% & 0.00\% \textit{(GT 3.1\%)} & \texttt{[0.64, 0.52, 0.59, 0.49, 0.38, 0.30]} & 0.1692 & 88.42 & \best{89.64} / 89.73 \\
    \rowcolor{rowhighlight}\textbf{\anchorgrad{} (Ours)} & \textbf{15.6\%\,$\to$\,8.1\%} & \textbf{21.9\%\,$\to$\,0.0\%} & \textbf{0.00\%} & \textbf{\texttt{[0.90, 0.35, 0.32, 0.26, 0.24, 0.30]}} & 0.1728 & 88.41$^\S$ & 89.61 / \best{89.75} \\
    \bottomrule
  \end{tabular}%
  }
  \par
  \parbox{\textwidth}{\raggedright\textit{Note:} Nash-MTL and Aligned-MTL$^\dagger$ also use stop-gradient classification decoupling, relative norm capping ($\rho_{1:4}{=}0.65,\rho_5{=}0.30$), and PDMS preference weights \texttt{[1.0, 0.60, 0.70, 0.60, 0.50, 0.25]}; $^\dagger$denotes evaluation under the extended adapter setting; $^*$the Naive Weighted Sum baseline was trained without per-epoch gradient probing, so its gradient columns report the shared Epoch-0 initialization diagnostic (counterfactual uncoordinated summation on Epoch-20 weights similarly yields 12.5\%--25.0\% negative-cosine conflict and \texttt{[0.27, 0.04, 0.03, 0.03, 0.03, 1.00]}), whereas Val L1 and PDMS are evaluated on the trained Epoch-20 Naive Weighted Sum checkpoint; $^\S$under deterministic zero-noise sampling, \anchorgrad{} Native reaches 88.55 PDMS.}
\end{table}

Even when Nash-MTL~\cite{navon2022nashmtl} and Aligned-MTL~\cite{senushkin2023alignedmtl} share our stop-gradient classification decoupling, relative norm capping, and PDMS preference weights, their symmetric bargaining and Gramian whitening objectives reduce primary cosine alignment to 0.57--0.64; despite lower open-loop validation $L_1$ error, their 120-candidate closed-loop scores reach only 89.58--89.73 PDMS. In contrast, \anchorgrad{} maintains \textbf{0.90} primary alignment throughout training (exceeding the $\sqrt{1-c^2}=0.866$ bound in Proposition~\ref{prop:fidelity}), reduces opposing \emph{Progress vs.\ Yield} conflict on the shared base from 21.9\% to 0.0\%, keeps effective shared-head negative conflict below $0.02\%$ across all epochs (0.00\% at Epochs 0 and 20), and yields the best closed-loop performance (89.75 PDMS under the bare Ranker; 90.04 PDMS for the full model).

\subsubsection{Expert Specialization and Leave-One-Out Analysis}
Across all 12,146 \texttt{navtest} scenes, Top-2 routing maintains balanced expert usage without collapse (\texttt{Progress} 31.6\%, \texttt{Turn} 14.3\%, \texttt{Yield} 22.1\%, and \texttt{Lane Ch.} 31.9\%, vs.\ the skewed 47.6\% / 15.8\% / 21.7\% / 14.9\% distribution in Aligned-MTL$^\dagger$).

\begin{table}[t]
  \centering
  \caption{\textbf{Single-branch evaluation (A, selecting from 20 candidates of one branch only) and post-hoc Leave-One-Out analysis (B, removing one branch from the 120-candidate pool)} within a single forward rollout across all 12,146 \texttt{navtest} scenes (bare Ranker, without Safety Check).}
  \label{tab:causal}
  \setlength{\tabcolsep}{3pt}
  \resizebox{\textwidth}{!}{%
  \begin{tabular}{lcccccccl}
    \toprule
    Branch Evaluation / LOO Analysis & NC $\uparrow$ & DAC $\uparrow$ & TTC $\uparrow$ & Comf. $\uparrow$ & EP $\uparrow$ & DDC $\uparrow$ & \textbf{PDMS} $\uparrow$ & Specialized Driving Role \\
    \midrule
    \rowcolor{subheadbg}\multicolumn{9}{l}{\textit{A. Single-branch evaluation (only 20 candidates from the specified branch)}} \\
    Shared Base (\texttt{Shared}) & 98.25 & 97.14 & \best{94.48} & 99.98 & 84.49 & \best{97.48} & 89.35 & Conservative safety base (\#1 TTC \& DDC) \\
    Progress Expert (\texttt{Progress}) & 97.72 & 97.18 & 93.08 & 99.89 & \best{85.71} & 97.25 & 89.21 & Longitudinal efficiency (\#1 EP, +1.22 vs.\ Base) \\
    Turn Expert (\texttt{Turn}) & 98.14 & 97.20 & 94.31 & 99.97 & 85.46 & 97.27 & \best{89.70} & Best single branch (exceeds 120c Ext.\ Ensemble) \\
    Yield Expert (\texttt{Yield}) & 98.16 & 97.27 & 93.91 & \best{99.99} & 85.47 & 97.38 & 89.60 & Smooth interactive yielding (\#1 Comfort) \\
    Lane-Change Expert (\texttt{Lane Ch.}) & \best{98.33} & \best{97.54} & 93.94 & 99.91 & 77.86 & 97.30 & 86.56 & High-clearance corridor fallback (\#1 NC \& DAC) \\
    \midrule
    \rowcolor{subheadbg}\multicolumn{9}{l}{\textit{B. Post-hoc Leave-One-Out analysis (paired single-rollout baseline: full 120c = 89.83)}} \\
    Remove \texttt{Turn} branch & 98.04 & 97.50 & 93.95 & 99.98 & 85.60 & 97.20 & 89.77 ($-$0.06) & Loses boundary-aware turning candidates \\
    Remove \texttt{Yield} branch & 98.03 & 97.51 & 94.03 & 99.98 & 85.59 & 97.19 & 89.81 ($-$0.02) & Loses reactive yielding backups \\
    Remove \texttt{Lane Ch.} branch & 98.01 & 97.43 & 93.94 & 100.00 & 85.76 & 97.23 & 89.81 ($-$0.02) & Loses high-clearance corridor fallback \\
    \rowcolor{rowhighlight}\textbf{Remove standalone \texttt{Progress}} & \best{98.12} & \best{97.53} & \best{94.25} & 99.98 & 85.62 & \best{97.25} & \best{89.94 (+0.11)} & \textbf{Validates \texttt{SafeBank-100} filtering (TTC +0.32)} \\
    \bottomrule
  \end{tabular}%
  }
\end{table}

Table~\ref{tab:causal}A (and Fig.~\ref{fig:pareto}a) evaluates each branch individually---scoring only the 20 candidates from one branch at a time---and shows clear diagonal specialization aligned with each expert's inputs and attention design: \texttt{Shared} leads TTC and Driving Direction Compliance (DDC, 94.48 / 97.48) as a conservative safety base; \texttt{Progress} leads Ego Progress (85.71, +1.22 over \texttt{Shared}); \texttt{Turn} reaches 89.70 PDMS from a single 20-candidate branch, surpassing the 120-candidate External Multi-Expert ensemble; \texttt{Yield} achieves the highest comfort (99.99); and \texttt{Lane Ch.} leads collision avoidance (NC, 98.33) and drivable-area compliance (DAC, 97.54). In full 120-candidate selection, all 6 branches contribute winning Top-1 plans---\texttt{Fused} 7.1\% (857 scenes), \texttt{Progress} 26.9\% (3,268), \texttt{Turn} 18.4\% (2,239), \texttt{Yield} 18.2\% (2,207), \texttt{Shared} 22.1\% (2,682), and \texttt{Lane Ch.} 7.4\% (893)---yet the coarse-BEV Ranker tends to over-select aggressive standalone \texttt{Progress} plans (26.9\%). The Leave-One-Out results in Table~\ref{tab:causal}B confirm our validation-selected \texttt{SafeBank-100} design: removing \texttt{Turn}, \texttt{Yield}, or \texttt{Lane Ch.} consistently reduces PDMS (by $-$0.06, $-$0.02, and $-$0.02), whereas filtering out standalone \texttt{Progress} candidates (while keeping \texttt{Progress} active inside Top-2 \texttt{Fused}) improves TTC by +0.32 and raises bare-Ranker score by +0.11 to 89.94 PDMS.

\subsection{Qualitative Results, Runtime Efficiency, and Error Analysis}
\label{sec:runtime}

\subsubsection{Qualitative Closed-Loop Comparison}
\begin{figure}[t]
  \centering
  \includegraphics[width=\textwidth]{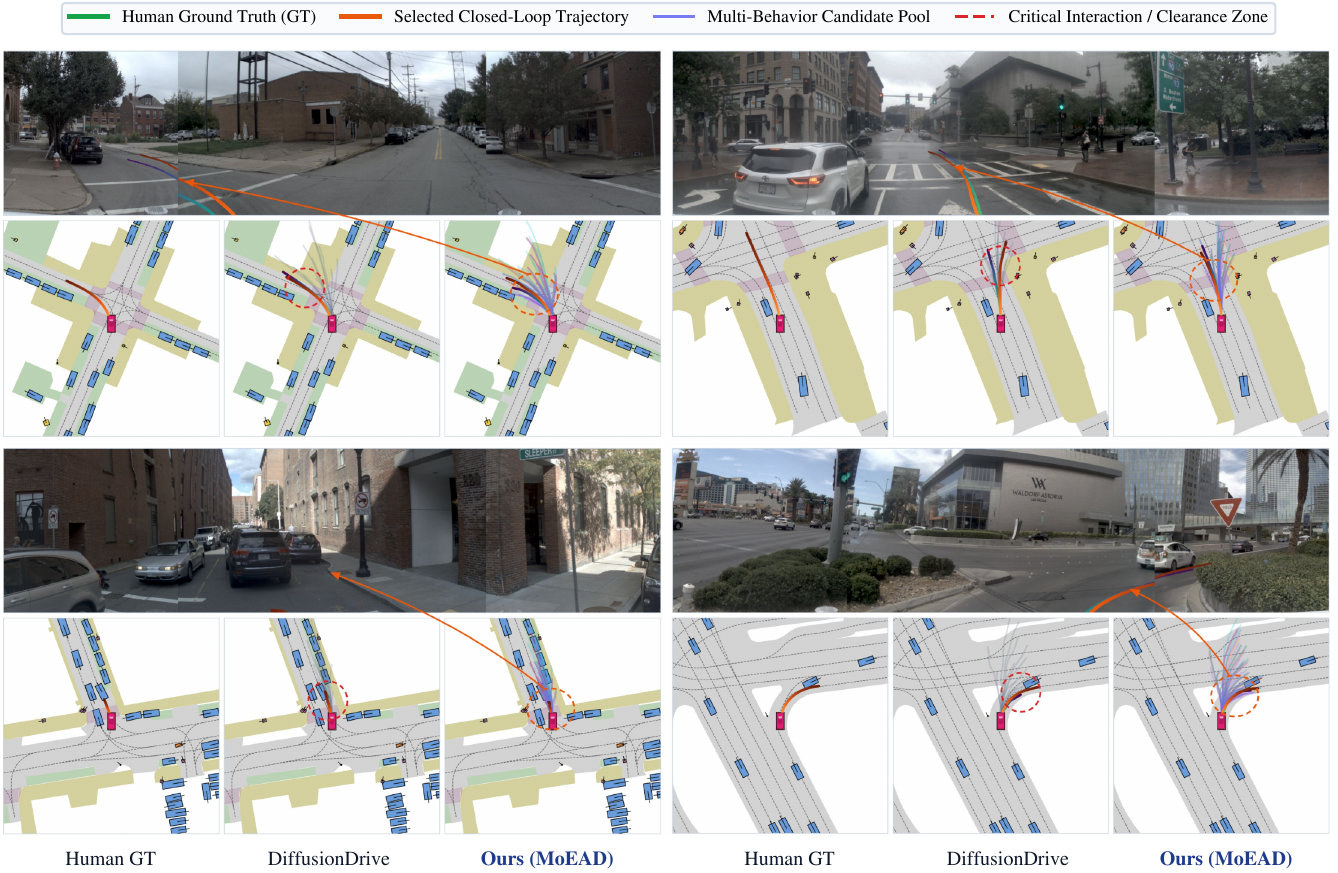}
  \caption{\textbf{Qualitative closed-loop comparison in urban \texttt{navtest} scenarios.} Stitched front-view camera images (top) and bird's-eye-view trajectories (bottom) for \texttt{Human GT}, \texttt{DiffusionDrive}, and \texttt{Ours} (\method{}) across an unprotected left turn, dynamic cut-in yielding, a narrow parked-vehicle corridor, and a sharp right turn.}
  \Description{Four urban driving scenarios comparing Human Ground Truth, DiffusionDrive, and MoEAD using front camera views and bird's-eye-view trajectory visualizations across an unprotected left turn, SUV cut-in yielding, narrow parked corridor, and tight right turn.}
  \label{fig:qualitative}
\end{figure}

In Fig.~\ref{fig:qualitative}, we compare \method{} with monolithic DiffusionDrive across four urban scenarios: (i) \emph{unprotected left turn} (top-left), where DiffusionDrive under-steers toward oncoming traffic, whereas \method{} uses bilateral road-boundary sampling in its \texttt{Turn} expert to follow the target-lane arc smoothly; (ii) \emph{dynamic vehicle cut-in} (top-right), where the agent-focused \texttt{Yield} expert anticipates the neighboring vehicle's merge early and maintains a safe longitudinal buffer; (iii) \emph{narrow street with parked vehicles} (bottom-left), where high-clearance candidates from the \texttt{Lane Change} expert together with the $0.25\,\text{m}$ Safety Check avoid right-curb encroachment; and (iv) \emph{yield-controlled sharp right turn} (bottom-right), where \method{} avoids the inner-curb grazing seen in the monolithic baseline.

\subsubsection{GPU Inference Efficiency, Hardware-Aware Execution, and Error Analysis}
\begin{figure}[t]
  \centering
  \includegraphics[width=\textwidth]{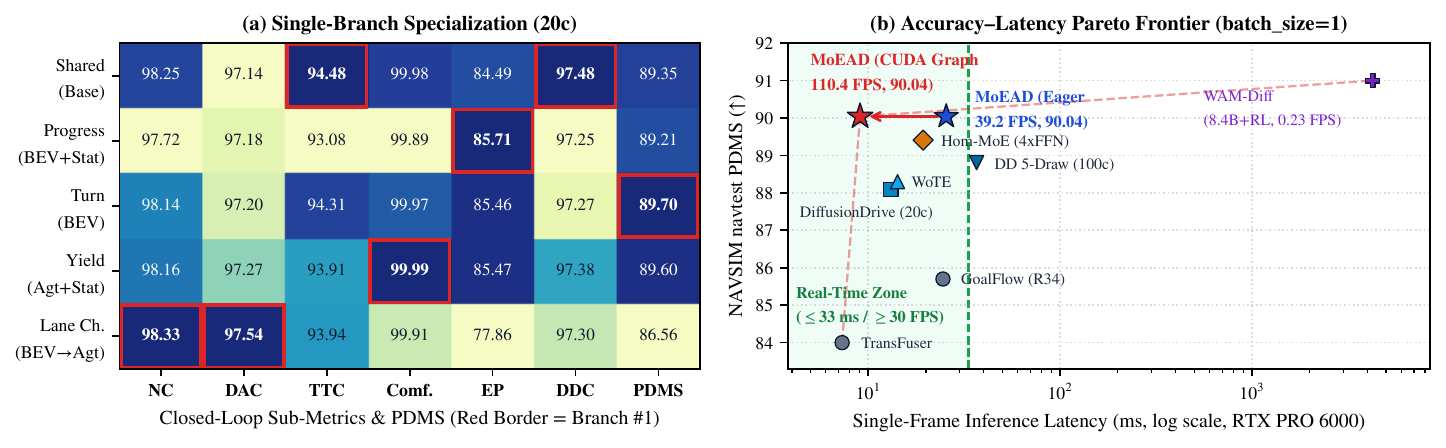}
  \caption{\textbf{Single-branch specialization heatmap and accuracy--latency trade-off.} (a) Column-normalized sub-metric heatmap from Table~\ref{tab:causal}A (red borders mark the top branch per metric), showing diagonal specialization across the five branches. (b) Single-frame latency (log scale) vs.\ \texttt{navtest} PDMS: \method{} advances the Pareto frontier in the real-time regime ($\le 33\,\text{ms}$ / $\ge 30\,\text{FPS}$).}
  \Description{Two-panel plot showing (a) a column-normalized heatmap of single-branch specialization across NC, DAC, TTC, Comfort, EP, DDC, and PDMS, and (b) a log-scale accuracy-versus-latency Pareto frontier chart showing MoEAD at 90.04 PDMS in the real-time planning zone.}
  \label{fig:pareto}
\end{figure}

As shown in Table~\ref{tab:runtime} and Fig.~\ref{fig:pareto}b, reusing frozen perception features and sharing the first denoising step allow \method{} to expand the candidate pool $5\times$ (from 20 to 100 trajectories) for only +1.0\,ms, compared with +23.0\,ms for 5-draw DiffusionDrive. On a single NVIDIA RTX PRO 6000 GPU, full \method{} uses 322\,MB of peak VRAM and runs in 25.5\,ms per frame (\textbf{39.2 FPS}) in standard PyTorch eager mode, and 9.1\,ms (\textbf{110.4 FPS}) under static FP32 CUDA Graph compilation (stage breakdown in Appendix~\ref{app:latency})---one to two orders of magnitude faster than billion-parameter VLA MoE planners. The VLA timings use different precision settings (Table~\ref{tab:runtime}). In FP32 CUDA Graph replay, the zero-parameter $0.25\,\text{m}$ Safety Check takes 0.066\,ms ($<$0.8\% of total latency). Across 200 scenes, Top-1 selection agrees with eager FP32 in 100\% of cases for FP32 CUDA Graph replay and 89\% for FP16 replay. FP16 replay takes 7.19\,ms (139.1\,FPS) with an average displacement error of 0.074\,m relative to eager FP32 (Appendix~\ref{app:latency}).

\begin{table}[t]
  \centering
  \caption{\textbf{Single-frame (\texttt{batch\_size=1}) parameter count, peak VRAM, latency, and throughput} on an NVIDIA RTX PRO 6000 GPU.}
  \label{tab:runtime}
  \setlength{\tabcolsep}{2pt}
  \resizebox{\textwidth}{!}{%
  \begin{tabular}{lcccccccc}
    \toprule
    Method & Backbone & \makecell{Params (M)\\Total / Active} & \makecell{Peak Mem\\(MB) $\downarrow$} & \makecell{Eager FP32\\Lat.\ (ms) $\downarrow$} & \makecell{Eager\\FPS $\uparrow$} & \makecell{CUDA Graph\\FP32 (ms) $\downarrow$} & \makecell{CUDA Graph\\FPS $\uparrow$} & \textbf{PDMS} $\uparrow$ \\
    \midrule
    TransFuser~\cite{chitta2023transfuser} / GoalFlow~\cite{xing2025goalflow} / WoTE~\cite{li2025wote} & R34 & 56.0 / 68.8 / 63.9 & 271 / 373 / 406 & 7.3 / 24.5 / 14.2 & 136.3 / 40.9 / 70.6 & 4.1 / --- / --- & 242.9 / --- / --- & 84.0 / 85.7 / 88.3 \\
    DriveMoE$^*$~\cite{yang2026drivemoe} / WAM-Diff$^*$~\cite{xu2025wamdiff} & 3B / 8.4B VLA & 3921 / 9143 & 7,613 / 26,398 & 265.7 / 4,256.6 & 3.8 / 0.23 & --- / --- & --- / --- & ---$^\ddagger$ / 91.0 \\
    \midrule
    DiffusionDrive (Native 20c / +Ranker 20c) & R34 & 60.7 / 61.2 & 289 / 290 & 13.1 / 13.7 & 76.2 / 73.0 & 5.5 / 5.6 & 182.3 / 177.5 & 88.09 / 88.88 \\
    DiffusionDrive (5-draw 100c + Ranker) & R34 & 61.2 / 60.9 & 290 & 36.7 & 27.3 & 10.5 & 95.0 & 88.81 \\
    Homogeneous 4$\times$FFN MoE (bare Ranker)$^\S$ & R34 & 70.0 / 65.4 & 324 & 19.3 & 51.8 & 7.2 & 139.3 & 89.41 \\
    \method{}-20 (20c + Selector) & R34 & 69.5 / 65.1 & 322 & 24.5 & 40.9 & 8.8 & 113.8 & 89.69 \\
    \rowcolor{rowhighlight}\textbf{\method{} (Full \texttt{SafeBank-100} + Selector)} & \textbf{R34} & \textbf{69.5 / 65.1} & \textbf{322} & \textbf{25.5} & \textbf{39.2} & \textbf{9.1} & \textbf{110.4} & \textbf{90.04} \\
    \bottomrule
  \end{tabular}%
  }
  \par
  \parbox{\textwidth}{\raggedright\textit{Note:} $^*$DriveMoE ($^\ddagger$evaluated on Bench2Drive) and WAM-Diff are benchmarked under their default reduced-precision settings; $^\S$PDMS reports the matched 120-candidate bare-Ranker score from Table~\ref{tab:hom_vs_het} (89.41 vs.\ 89.75 for \method{} under the same setting); MoE parameter counts report Total / Single-query Top-2 active parameters.}
\end{table}

Error attribution across all 12,146 test scenes shows that comfort is nearly saturated (99.98, only 2 violations), while remaining PDMS loss comes mainly from three failure modes: off-road curb excursions ($\text{NC}{=}1, \text{DAC}{=}0$: 266 scenes, $-$2.19 points), collision-free close interactions with low TTC margins (461 scenes, $-$1.58 points), and at-fault collisions ($\text{DAC}{=}1, \text{NC}{<}1$: 224 scenes, $-$1.83 points). Furthermore, on the 2,000 held-out validation scenes (Appendix~\ref{app:val_audit}), the simulator oracle of our 100-candidate pool reaches \textbf{98.95 PDMS} (99.01 for 120 candidates) versus 93.81 PDMS achieved by the frozen Selector---a 5.15-point selection gap indicating that remaining errors arise primarily from coarse-BEV Ranker selection rather than candidate generation. Joint generator--scorer fine-tuning, differentiable boundary constraints, and reactive closed-loop evaluation are therefore natural directions for future work.

\section{Conclusion}
\label{sec:conclusion}

We presented \textbf{\method{}}, a compact end-to-end diffusion planner that combines shared computation with behavior-specific specialization. With 12.56M trainable parameters atop a frozen perception backbone, \method{} generates diverse trajectory candidates in a single two-step denoising pass. To coordinate multi-branch training, we introduced \textbf{\anchorgrad{}}, which provides a theoretical lower bound on primary-gradient alignment before optimizer preconditioning and incurs no additional inference cost.

On NAVSIM \texttt{navtest} under non-reactive simulation, \method{} achieves a mean PDMS of \textbf{89.98} across three inference-noise seeds, with a peak of \textbf{90.04}. On an NVIDIA RTX PRO 6000 at batch size one, expanding the candidate pool from 20 to 100 adds only \textbf{1.0\,ms} for \method{}, compared with \textbf{23.0\,ms} for repeated DiffusionDrive sampling with the same ranker in eager FP32. \method{} runs at \textbf{39.2 FPS} with \textbf{322\,MB} of peak GPU memory and reaches \textbf{110.4 FPS} with FP32 CUDA Graph replay. Compared with WAM-Diff at its default reduced precision on the same GPU, \method{} in eager FP32 achieves a 167-fold inference speedup and uses approximately $1/82$ of the peak GPU memory.

\textbf{These results suggest that sharing computation across specialized experts can expand the range of driving behaviors considered within a limited inference budget.} The 5.15-point gap between the frozen Selector and the candidate-pool oracle on held-out validation highlights the potential for improving trajectory selection. Future work will investigate joint generator--scorer training, differentiable road-boundary supervision, reactive closed-loop evaluation, and deployment on resource-constrained automotive hardware.

\appendix
\section{Full Hyperparameter Specification}
\label{app:hyperparams}

Table~\ref{tab:hyperparams} summarizes all architectural, training, \anchorgrad{}, and selector hyperparameters used in \method{}. All training runs employ 4-GPU DistributedDataParallel (DDP); per-task gradients on $\Theta_{\text{base}}$ and $\Theta_{\text{reg}}$ are aggregated across workers before solving Eqs.~\eqref{eq:budget_cap}--\eqref{eq:cagrad_dual}, ensuring consistent coordinated updates across processes.

\begin{table}[!htbp]
  \centering
  \caption{\textbf{Complete hyperparameter specification for \method{}.}}
  \label{tab:hyperparams}
  \small
  \setlength{\tabcolsep}{6pt}
  \begin{tabular}{@{}lp{0.57\textwidth}@{}}
    \toprule
    Category / Parameter & Value \\
    \midrule
    Frozen Perception Backbone & Pretrained ResNet-34 TransFuser (56.49M) \\
    Decoder Layers / $d_{\text{model}}$ / Heads & $2$ / $256$ / $8$ \\
    Trainable Decoder Params (Hetero / Hom) & 12,563,770 (12.56M) / 13,097,258 (13.10M) \\
    Expert FFN Hidden Width (Hetero / Hom) & $512$ / $998$ \\
    Sparse Router & Top-$2$ of $4$, 9-D geometric summary + ego status, $\sigma_{\text{train}}=0.1$ \\
    Diffusion Schedule (Train / Infer) & $T_{\text{trunc}}=50$ / 2-step DDIM ($t_{\text{init}}{=}8, k\in\{10,0\}$) \\
    Training Epochs / GPUs / Total Batch & $20$ / $4$ GPUs / $128$ ($32$ per GPU; best ckpt at Epoch 19 by val composite $L_1$) \\
    Optimizer / Weight Decay / Grad Clip & AdamW / $1\times 10^{-4}$ / $1.0$ \\
    Learning Rates (MoE / Shared) & $2\times 10^{-4}$ / $4\times 10^{-5}$ (300-step linear warmup, cosine decay to $0.05\times$) \\
    Loss Weights ($\lambda_{\text{opt}}, \lambda_{1:4}, \lambda_{\text{sh}}$) & $1.0,\; 0.6,\; 0.2$ \\
    Loss Weights ($\lambda_{\text{cls}}, \lambda_{\text{gt}}, \lambda_{\text{bal}}, \lambda_{\text{gt-exp}}$) & $0.5,\; 0.5,\; 0.01,\; 0.02$ \\
    Temperatures ($\tau_{\text{reg}}, \tau_{\text{cls}}$) / GT Tie-Break & $0.12,\; 0.08$ / $-0.005$ \\
    \anchorgrad{} Radius $c$ / Caps ($\rho_{1:4}, \rho_5$) & $0.5$ / ($0.65,\; 0.30$), 30 simplex projected-gradient steps \\
    Frozen Trajectory Ranker & 1-layer 4-head Cross-Attn, $d{=}128$, 435,334 trainable params (+2,304 buffers) \\
    Safety Check $(\alpha_{\text{dac}}, \alpha_{\text{obs}}, \beta_c)$ & $(0.02, 0.04, 0.02)$ calibrated once on 2,000 held-out validation scenes \\
    \bottomrule
  \end{tabular}
\end{table}

\section{Offline Multi-Behavior Target Formulas and Validation Audit}
\label{app:targets}

On \texttt{navtrain} (85,109 training scenes), each of the $N{=}20$ prior trajectory anchors stores 6 closed-loop simulator-scored variants $j \in \{0,\dots,5\}$ ($j{=}0$: base DiffusionDrive rollout; $j\in\{1,\dots,5\}$: precomputed single-metric residual reference trajectories) annotated with closed-loop sub-metrics $(\text{NC}_j, \text{DAC}_j, \text{TTC}_j, \text{Comf.}_j, \text{EP}_j, \text{PDMS}_j)$. Denoting the collision-free on-road feasible set by $\mathcal{F}=\{j : \text{NC}_j \ge 0.99 \land \text{DAC}_j \ge 0.99\}$, trajectory arc length by $\text{arc}_j = \sum_{h=1}^{H}\|p_{j,h}-p_{j,h-1}\|_2$, mean heading-change rate by $\text{curv}_j = \frac{1}{H-1}\sum_{h=2}^{H}|\psi_{j,h}-\psi_{j,h-1}|$, and mean lateral deviation from base variant $j{=}0$ by $d_{\text{lat},j} = \frac{1}{H}\sum_{h=1}^{H}\|p_{j,h}-p_{0,h}\|_2$, per-anchor supervision target indices $j^\star_b$ are defined as:
\begin{itemize}
  \item \textbf{\texttt{Fused} (Optimal PDMS):} $j^\star_{\text{opt}} = \arg\max_j \text{PDMS}_j$;
  \item \textbf{\texttt{Shared} (Base Identity):} $j^\star_{\text{sh}} = 0$;
  \item \textbf{\texttt{Progress}:} maximizes $0.05\,\text{arc}_j + \text{EP}_j + 0.1\,\text{PDMS}_j$ for $j \in \mathcal{F}$ (fallback $\text{PDMS}_j - 10$ if $j \notin \mathcal{F}$);
  \item \textbf{\texttt{Turn}:} $j^\star_{\text{turn}} = \arg\max_j \big(2.0\,\text{DAC}_j + 1.0\,\text{NC}_j + 0.3\,\text{Comf.}_j + 0.1\,\text{PDMS}_j - 0.05\,\text{curv}_j\big)$;
  \item \textbf{\texttt{Yield}:} maximizes $2.0\,\text{TTC}_j +\allowbreak 1.2\,\text{PDMS}_j +\allowbreak 0.3\,\text{Comf.}_j -\allowbreak 0.002\,\text{arc}_j$ over feasible $j \in \mathcal{F}$,\newline with fallback $2.0\,\text{NC}_j\text{DAC}_j\text{TTC}_j +\allowbreak 0.6\,\text{PDMS}_j$ when $j \notin \mathcal{F}$;
  \item \textbf{\texttt{Lane Change}:} maximizes $1.2\,\text{PDMS}_j +\allowbreak 0.15\min(d_{\text{lat},j}, 2.5) +\allowbreak 0.3\,\text{TTC}_j$ over feasible $j \in \mathcal{F}$,\newline with fallback $\text{PDMS}_j - 10$ when $j \notin \mathcal{F}$.
\end{itemize}

\subsection{Held-Out Validation Audit of \texttt{SafeBank-100} and Safety Coefficients}
\label{app:val_audit}

Candidate pool filtering and the exponents in Eq.~\eqref{eq:safety_check} were calibrated on 2,000 held-out validation scenes prior to test evaluation: the full 120-candidate pool achieved $93.6532$ validation PDMS ($93.7737$ with Safety Check; 120-candidate oracle $99.0124$), whereas excluding the 20 standalone \texttt{Progress} candidates (\texttt{SafeBank-100}) achieved higher validation PDMS both before ($93.6810$) and after ($93.8063$, leaving a $5.15$-point selection gap relative to the $98.9530$ validation oracle) calibrating $(\alpha_{\text{dac}}, \alpha_{\text{obs}}, \beta_c) = (0.02, 0.04, 0.02)$ (a soft-gated 120-candidate variant \texttt{Guarded-120} with progression discount $\gamma_{\text{prog}}{=}0.985$ reached $93.8105$ on validation).

\section{Sampling Variance, Deterministic (\texorpdfstring{$z{=}0$}{z=0}), and Antithetic Verification}
\label{app:seeds}

To assess robustness to initial DDIM Gaussian sampling noise at $t_{\text{init}}{=}8$, Table~\ref{tab:seeds} reports results across three independent noise seeds (42, 43, 44), deterministic zero-noise inference ($z=\mathbf{0}$), and antithetic 2-draw sampling ($\{+z, -z\}$, 200 candidates) across all 12,146 \texttt{navtest} scenes. \method{} exhibits low sampling variance ($89.9846\,{\pm}\,0.0624$ PDMS across seeds, with two seeds above $90.0$), and soft-gated \texttt{Guarded-120} yields virtually identical performance ($89.9838\,{\pm}\,0.0667$, peak $90.0410$).

\begin{table}[!htbp]
  \centering
  \caption{\textbf{Multi-seed evaluation, deterministic ($z{=}0$) inference, and antithetic 2-draw verification across all 12,146 NAVSIM \texttt{navtest} scenes.}}
  \label{tab:seeds}
  \setlength{\tabcolsep}{4.1pt}
  \resizebox{\textwidth}{!}{%
  \begin{tabular}{lcccccc}
    \toprule
    Evaluation Mode / Seed & NC $\uparrow$ & DAC $\uparrow$ & TTC $\uparrow$ & Comf. $\uparrow$ & EP $\uparrow$ & \textbf{PDMS} $\uparrow$ \\
    \midrule
    \method{}-20 (+ Safety Check) --- Seed 42 / 43 / 44 & 98.06 & 97.42 & 93.91 & 99.99 & 85.51 & 89.63 / 89.69 / 89.69 (\textbf{89.67\,$\pm$\,0.03}) \\
    \method{}-120 (w/o Safety Check) --- Seed 42 / 43 / 44 & 98.08 & 97.45 & 93.89 & 99.98 & 85.62 & 89.60 / 89.78 / 89.78 (\textbf{89.72\,$\pm$\,0.08}) \\
    \method{}-120 (+ Safety Check) --- Seed 42 / 43 / 44 & 98.10 & 97.61 & 93.97 & 99.99 & 85.73 & 89.80 / 89.96 / 89.91 (\textbf{89.89\,$\pm$\,0.07}) \\
    \method{} (\texttt{SafeBank-100}, w/o Safety) --- Seed 42 / 43 / 44 & 98.15 & 97.46 & 94.19 & 99.98 & 85.55 & 89.75 / 89.87 / 89.88 (\textbf{89.83\,$\pm$\,0.06}) \\
    \midrule
    \method{} (\texttt{SafeBank-100} + Safety) --- Seed 42 & 98.18 & 97.57 & 94.12 & 100.00 & 85.60 & 89.8972 \\
    \method{} (\texttt{SafeBank-100} + Safety) --- Seed 43 & 98.11 & 97.72 & 94.20 & 99.98 & 85.68 & \textbf{90.0393} \\
    \method{} (\texttt{SafeBank-100} + Safety) --- Seed 44 & 98.20 & 97.60 & 94.32 & 99.98 & 85.65 & \textbf{90.0173} \\
    \rowcolor{rowhighlight}\textbf{\method{} (\texttt{SafeBank-100} + Safety) --- 3-Seed Mean} & \textbf{98.16} & \textbf{97.63} & \textbf{94.21} & \textbf{99.99} & \textbf{85.64} & \textbf{89.9846\,$\pm$\,0.0624} \\
    \method{} (\texttt{Guarded-120} + Safety) --- 3-Seed Mean (Peak) & 98.16 & 97.63 & 94.21 & 99.99 & 85.65 & 89.9838\,$\pm$\,0.0667 (\textbf{90.0410}) \\
    \midrule
    Deterministic Zero-Noise ($z{=}0$) --- Native 20c (w/o Ranker) & 98.15 & 96.19 & 94.65 & 100.00 & 83.57 & 88.5502 \\
    Deterministic Zero-Noise ($z{=}0$) --- \texttt{SafeBank-100} + Safety & 97.98 & 97.46 & 93.76 & 99.98 & 85.68 & 89.6731 \\
    Antithetic 2-Draw ($\pm z$, 200c) + Safety & 98.06 & 97.65 & 94.23 & 99.98 & 85.62 & 89.9662 \\
    \bottomrule
  \end{tabular}%
  }
\end{table}

\section{Four-Stage Latency Breakdown and Parameter Accounting}
\label{app:latency}

Table~\ref{tab:stage_breakdown} decomposes single-frame (\texttt{batch\_size=1}) latency across all four pipeline stages on an NVIDIA RTX PRO 6000 GPU (50 warmup iterations followed by 200 timed iterations; measured in a separate per-stage profiling run, accounting for the minor 0.2\,ms eager-mode difference from Table~\ref{tab:runtime}). Under static FP32 CUDA Graph compilation, the $0.25\,\text{m}$ Safety Check takes 0.066\,ms ($<$0.8\% of total runtime), and outputs match eager FP32 execution across a 200-scene verification subset (100.0\% Top-1 selection agreement; FP16 CUDA Graph runs in 7.19\,ms / 139.1 FPS with 89.0\% Top-1 agreement and 0.074\,m ADE). Within the 12.56M trainable Hetero-MoE decoder (12,563,770 parameters), the warm-started shared base and heads account for 4.23M, the four behavior experts for 8.20M (4.10M active per trajectory query under Top-2 routing), and the router for 0.136M; combined with the frozen TransFuser backbone (56.49M, including an unused 0.269M auxiliary 2D box head) and frozen Ranker (0.435M), total / per-query active / multi-branch touched parameters are 69.49M / 65.12M / 69.22M.

\begin{table}[!htbp]
  \centering
  \caption{\textbf{Four-stage single-frame latency breakdown (\texttt{batch\_size=1}, NVIDIA RTX PRO 6000).}}
  \label{tab:stage_breakdown}
  \setlength{\tabcolsep}{3pt}
  \resizebox{\textwidth}{!}{%
  \begin{tabular}{llcccccc}
    \toprule
    Execution Mode & Planner Configuration & \makecell{Stage A:\\Perception} & \makecell{Stage B:\\2-Step Decoder} & \makecell{Stage C:\\Frozen Ranker} & \makecell{Stage D:\\0.25m Safety} & \makecell{Total\\(ms)} & FPS $\uparrow$ \\
    \midrule
    Eager FP32 & DiffusionDrive (Native 20c) & 7.50 (57.4\%) & 5.57 (42.6\%) & 0.000 (0.0\%) & 0.000 (0.0\%) & 13.08 & 76.5 \\
    Eager FP32 & DiffusionDrive (5-draw 100c + Ranker) & 7.92 (21.9\%) & 27.42 (75.9\%) & 0.804 (2.2\%) & 0.000 (0.0\%) & 36.15 & 27.7 \\
    Eager FP32 & \method{}-20 (+ Ranker + Safety) & 7.71 (32.0\%) & 15.20 (63.0\%) & 0.759 (3.1\%) & 0.456 (1.9\%) & 24.13 & 41.5 \\
    Eager FP32 & \textbf{\method{} (\texttt{SafeBank-100} + Safety)} & 7.72 (30.5\%) & 16.34 (64.6\%) & 0.762 (3.0\%) & 0.458 (1.8\%) & 25.28 & 39.6 \\
    \midrule
    CUDA Graph FP32 & DiffusionDrive (Native 20c) & 4.24 (77.4\%) & 1.24 (22.6\%) & 0.000 (0.0\%) & 0.000 (0.0\%) & 5.47 & 182.7 \\
    CUDA Graph FP32 & \method{}-20 (+ Ranker + Safety) & 4.24 (48.2\%) & 4.34 (49.4\%) & 0.150 (1.7\%) & 0.062 (0.7\%) & 8.79 & 113.8 \\
    \rowcolor{rowhighlight}CUDA Graph FP32 & \textbf{\method{} (\texttt{SafeBank-100} + Safety)} & 4.23 (46.8\%) & 4.59 (50.7\%) & 0.164 (1.8\%) & \textbf{0.066 (0.7\%)} & \textbf{9.06} & \textbf{110.4} \\
    \midrule
    CUDA Graph FP16 & \method{} (\texttt{SafeBank-100} + Safety) & 3.04 (42.3\%) & 3.96 (55.1\%) & 0.113 (1.6\%) & 0.069 (1.0\%) & 7.19 & 139.1 \\
    \bottomrule
  \end{tabular}%
  }
\end{table}

\end{document}